%% file: V1-review.tex
\newcommand{\SFTitleTask}{Reasoning}
\newcommand{\SFEpisodePalette}{Coral}
\newcommand{\SFTablePalette}{Sky}
\input{stream-version}
\RequirePackage{fix-cm}
\PassOptionsToPackage{table}{xcolor}
\PassOptionsToPackage{unicode,bookmarksnumbered,linktoc=all}{hyperref}
\PassOptionsToPackage{sort}{natbib}
\documentclass{fairmeta}
\usepackage{sf-report}
\input{report-layout}
\input{theme}
\input{rowstyle}

\newcommand{\SFauthors}{You Qin, Bobo Li, Roger Zimmermann, Hao Fei}
\hypersetup{
  bookmarksdepth=3,
  pdftitle={StreamFork: Ultra-Fast Parallel Streaming Video \SFTitleTask},
  pdfauthor={\SFauthors},
  pdfsubject={Shared-state inference for proactive response, history recall and real-time perception}
}


\input{evidence/responder-pairs.tex}
\input{evidence/pool.tex}

\input{evidence/ovobench.tex}

\input{evidence/budget.tex}
\input{evidence/stage1.tex}


\input{evidence/monitor-budgets.tex}
\input{evidence/response-audit.tex}

\input{evidence/xstream-schedule.tex}

\renewcommand{\ThinRule}{\midrule[.28pt]}
\newcommand{\SFtbl}{\SFTabFont\renewcommand{\arraystretch}{1.12}}

\title{\fontsize{18}{21.8}\selectfont%
  \color{SFHeading}\textcolor{SFPrimary}{StreamFork:} Ultra-Fast Parallel Streaming Video \SFTitleTask}
\author[1,*]{You Qin}
\author[1]{Bobo Li}
\author[1]{Roger Zimmermann}
\author[2,\dagger]{Hao Fei}
\affiliation[1]{National University of Singapore}
\affiliation[2]{University of Oxford}
\abstract{Streaming video assistants decide at every update whether to stay silent, record or reply, but
replies are rare, so their cost is dominated by waiting. Common proactive designs call the answer generator for
each waiting decision, and separate monitors for concurrent requests re-encode the same frames. We present \textbf{StreamFork}, a dual-system framework for parallel streaming video reasoning.
A lightweight monitor scores each decision without decoding and calls a frozen responder only when needed.
Each update is encoded once into a bounded cache shared by all requests, and AV-Fork Attention gives each
request a private branch that matches a separate pass in exact arithmetic. A cumulative-sum rule and episode
tuning time the first alert. With a visual 4B monitor, StreamFork improved all four proactive benchmarks with
41.4\% to 99.4\% fewer calls to OneStreamer-4B and raised OmniMMI-PA first-alert accuracy from 50.5\% to
64.0\%. It cut service time per update by $\SFBudgetSpeedup\times$ on ProactiveVideoQA, and shared encoding
made monitoring $\SFMonitorSpeedup\times$ faster with 16 concurrent requests.}

\metadata[Project and Code]{\url{https://omnijev.github.io/StreamFork/}}

\begin{document}
\maketitle
\begingroup\renewcommand{\thefootnote}{}\setlength{\footnotesep}{8pt}%
\footnotetext{$^{*}$Contact: \href{mailto:qinyou@u.nus.edu}{qinyou@u.nus.edu}}%
\footnotetext{$^{\dagger}$Correspondence: \href{mailto:haofei7419@gmail.com}{haofei7419@gmail.com}}%
\endgroup

\begingroup\setlength{\parskip}{0pt}
\input{figures/caption-\StreamVersion.tex}
\footnotesize\color{Slate}%
\noindent Cropped frames and waveform from \href{https://video.blender.org/videos/watch/23f3ef79-15dc-44c5-aa45-cf92e78a4509}{\emph{Caminandes 3: Llamigos}}, \textcopyright~Blender Foundation
(\href{https://creativecommons.org/licenses/by/4.0/}{CC BY 4.0}). Side clips from \href{https://www.pexels.com/license/}{Pexels}.\par
\endgroup
\clearpage
\setlength{\parskip}{3.05pt plus .7pt minus .6pt}
\setlength{\textfloatsep}{10pt plus 2pt minus 2pt}
\titlespacing*{\section}{0pt}{11.5pt plus 1pt minus 1pt}{6pt}
\titlespacing*{\subsection}{0pt}{9pt plus 1pt minus 1pt}{4pt}
\fontsize{9.75}{11.2}\selectfont
\input{sections/intro}
\input{sections/related}
\input{sections/method}
\setlength{\parskip}{4pt plus .7pt minus .6pt}
\titlespacing*{\section}{0pt}{13pt plus 1pt minus 1pt}{7pt}
\titlespacing*{\subsection}{0pt}{10pt plus 1pt minus 1pt}{5pt}
\setlength{\textfloatsep}{13pt plus 2pt minus 2pt}
\fontsize{9.85}{11.8}\selectfont
\input{sections/training}
\input{sections/experiments}

\input{sections/conclusion}

\clearpage
\section*{Limitations}
StreamFork is evaluated mainly on public benchmarks in which each stream
serves few concurrent requests, and its behavior under large-scale,
multi-user deployment remains to be studied. The monitor chooses among
predefined options, so open-ended needs still rely on the responder, and
answer quality is bounded by the frozen responder. Our efficiency
measurements use a single GPU configuration, and real-time performance
in practice also depends on hardware, scheduling and workload. Extending
StreamFork to longer streams, richer modalities and adaptive scheduling
is a direction for future work.

\setlength{\bibsep}{4.35pt plus .45pt minus .35pt}
\renewcommand{\bibfont}{\small\interlinepenalty=10000\relax}
\makeatletter
\g@addto@macro\UrlBreaks{\do\0\do\1\do\2\do\3\do\4\do\5\do\6\do\7\do\8\do\9}
\makeatother
\bibliographystyle{abbrvnat}
\bibliography{references}

\setlength{\parskip}{3pt plus .8pt minus .6pt}
\fontsize{9.35}{11.0}\selectfont
\titlespacing*{\section}{0pt}{10pt}{5pt}
\titlespacing*{\subsection}{0pt}{8pt}{4pt}
\input{sections/appendix}

\end{document}

%% file: stream-version.tex
\providecommand{\StreamVersion}{X}

%% file: report-layout.tex
\renewcommand{\affiliationformat}[2][]{{\fontsize{9.15}{11.05}\selectfont
  \color{Slate}$^{#1}$#2}}
\patchcmd{\mymaketitle}{\setlength{\parskip}{0.5cm}}{\setlength{\parskip}{0.355cm}}{}{\PackageError{sf-report}{Title spacing unavailable}{}}
\patchcmd{\mymaketitle}{\vskip 0.29cm}{\vskip 0.18cm}{}{\PackageError{sf-report}{Metadata spacing unavailable}{}}
\patchcmd{\mymaketitle}{\vskip 0.2cm \affiliationlist\par}{\vskip 0.095cm \affiliationlist\par}{}{\PackageError{sf-report}{Affiliation spacing unavailable}{}}

\providecommand{\doi}[1]{doi: {\urlstyle{rm}\href{https://doi.org/#1}{\nolinkurl{#1}}}}

\definecolor{SFAccent}{HTML}{086F68}
\definecolor{SFNeutral}{HTML}{4E657F}
\definecolor{SFRule}{HTML}{8B9CAE}
\definecolor{SFGrid}{HTML}{D5DFE6}
\definecolor{SFInk}{HTML}{163149}
\definecolor{SFBlue}{HTML}{285EA5}
\newcommand{\SFbest}[1]{{\color{black}\bfseries #1}}
\newcommand{\SFkey}[1]{{\sffamily\bfseries\color{black}#1}}
\newenvironment{ResultTable}{%
  \begin{SFtable}%
  \renewcommand{\Head}[1]{{\bfseries\color{black}##1}}%
  \renewcommand{\Number}[1]{\SFbest{##1}}%
  \setlength{\heavyrulewidth}{.59pt}%
  \setlength{\lightrulewidth}{.365pt}%
  \setlength{\cmidrulewidth}{.32pt}%
  \arrayrulecolor{SFRule}%
  \renewcommand{\ThinRule}{\arrayrulecolor{SFGrid}\midrule[.37pt]\arrayrulecolor{SFRule}}%
}{\end{SFtable}\arrayrulecolor{black}}
\newcommand{\ResultGraphic}[3]{%
  \par\addvspace{5pt}\noindent\begin{minipage}{\linewidth}
  \centering\setlength{\parskip}{0pt}%
  \resizebox{\linewidth}{!}{\begin{minipage}{475bp}\centering
    \renewcommand{\rmdefault}{qpl}\rmfamily
    \renewcommand{\textbf}[1]{{\bfseries #\linewidth}}%
    \setlength{\parskip}{0pt}\input{figures/#1.tex}\par
  \end{minipage}}\par
  \captionof{figure}{#3}\label{#2}%
  \end{minipage}\par\addvspace{5pt}}
\newcommand{\SFplottext}{\fontfamily{qtm}\fontsize{9.35}{10.5}\selectfont}
\newcommand{\SFplothead}{\sffamily\bfseries\fontsize{9.6}{11}\selectfont}
\newcommand{\SFplotnote}{\fontfamily{qtm}\fontsize{8.45}{9.5}\selectfont}
\tikzset{sfresult/.style={x=1bp,y=1bp,inner sep=0pt,outer sep=0pt,font=\SFplottext,
 text=FigInk,line cap=round,line join=round},
 sfaxis/.style={font=\SFplotnote,text=SFNeutral},sflabel/.style={font=\SFplothead,text=black},
 sfguideline/.style={draw=SFGrid,line width=.45bp},sfjoint/.style={draw=SFNeutral!64,line width=1.25bp}}
\newcommand{\SFbefore}[2]{\draw[SFNeutral,line width=1.05bp,fill=white] (#1,#2) circle (2.35bp);}
\newcommand{\SFafter}[2]{\fill[SFAccent] (#1-2.35,#2-2.35) rectangle (#1+2.35,#2+2.35);}
\newcommand{\SFpair}[5]{%
  \draw[sfjoint] (#2,#1) -- (#3,#1);
  \SFbefore{#2}{#1}\SFafter{#3}{#1}%
  \ifdim #2pt<#3pt
    \node[anchor=east,text=SFNeutral] at (#2-4.6,#1) {#4};
    \node[anchor=west,text=black,font=\SFplottext\bfseries] at (#3+4.6,#1) {#5};
  \else
    \node[anchor=west,text=SFNeutral] at (#2+4.6,#1) {#4};
    \node[anchor=east,text=black,font=\SFplottext\bfseries] at (#3-4.6,#1) {#5};
  \fi}

%% file: theme.tex
\input{themes/\SFTheme.tex}
\providecolor{SFCoverPanel}{named}{SFPanel}
\colorlet{metabg}{SFCoverPanel}
\colorlet{metafg}{SFBody}
\colorlet{metablue}{SFPrimary}
\colorlet{Ink}{SFBody}
\colorlet{Mist}{SFPanel}
\colorlet{Blue}{SFPrimary}
\colorlet{GreyRule}{SFFineRule}
\colorlet{Slate}{SFSecondary}
\colorlet{SFAccent}{SFPrimary}
\colorlet{SFNeutral}{SFSecondary}
\colorlet{SFGrid}{SFFineRule!61}
\colorlet{SFRule}{SFPrimary!40!SFSecondary!79}
\colorlet{SFInk}{SFHeading}
\colorlet{SFBlue}{SFPrimary}
\colorlet{FigRule}{SFFineRule!85}
\colorlet{FigNavy}{SFHeading}
\colorlet{FigInk}{SFBody}
\colorlet{FigGrey}{SFSecondary}
\colorlet{FigSteel}{SFPrimary!59}
\definecolor{SFWatch}{HTML}{356FC4}
\definecolor{SFChoice}{HTML}{168C7C}
\definecolor{SFVerify}{HTML}{DB7C30}
\definecolor{SFScore}{HTML}{9363B8}
\colorlet{FigTeal}{SFWatch}
\colorlet{FigMoss}{SFChoice}
\colorlet{FigAmber}{SFVerify}
\colorlet{FigPlum}{SFScore}
\colorlet{FigTealLt}{SFWatch!13}
\colorlet{FigMossLt}{SFChoice!14}
\colorlet{FigAmberLt}{SFVerify!15}
\colorlet{FigPlumLt}{SFScore!13}
\hypersetup{colorlinks,linkcolor=SFPrimary,citecolor=SFPrimary,urlcolor=SFPrimary}
\titleformat*{\section}{\Large\sffamily\bfseries\color{SFHeading}}
\titleformat*{\subsection}{\large\sffamily\bfseries\color{SFHeading}}
\titleformat*{\subsubsection}{\normalsize\sffamily\bfseries\color{SFHeading}}
\newcommand{\SFMonitorSpeedup}{8.36}

%% file: themes/A.tex
\definecolor{SFCoverPanel}{HTML}{F1F8FF}
\definecolor{SFPanel}{HTML}{E5F2FF}
\definecolor{SFPrimary}{HTML}{1159BA}
\definecolor{SFHeading}{HTML}{102F53}
\definecolor{SFBody}{HTML}{152940}
\definecolor{SFSecondary}{HTML}{375570}
\definecolor{SFFineRule}{HTML}{A3C1DA}
\definecolor{SFCompare}{HTML}{BA591E}

%% file: rowstyle.tex
\colorlet{SFRowNeutral}{SFHeading!4!white}
\colorlet{SFRowMain}{SFPrimary!9!white}
\colorlet{SFRowOther}{SFScore!12!white}
\colorlet{SFRowFaint}{SFPrimary!4!white}
\colorlet{SFHeaderFill}{SFPrimary!7!white}
\ifdefstring{\SFTablePalette}{Sky}{%
  \colorlet{SFRowNeutral}{SFRowMain}%
  \colorlet{SFRowOther}{SFRowMain}}{}
\ifdefstring{\SFTablePalette}{Stripe}{%
  \colorlet{SFRowNeutral}{SFPrimary!11!white}%
  \colorlet{SFRowMain}{SFRowNeutral}%
  \colorlet{SFRowOther}{SFRowNeutral}%
  \def\SFShadeAlternate{\SFRowFill{SFRowFaint}}%
}{\def\SFShadeAlternate{}}
\makeatletter
\newcommand{\SFRowFill}[1]{%
  \noalign{\begingroup\color{#1}%
    \hrule width\linewidth height\dimexpr\ht\@arstrutbox+\dp\@arstrutbox\relax
    \kern-\dimexpr\ht\@arstrutbox+\dp\@arstrutbox\relax
    \endgroup}}
\makeatother
\newcommand{\SFBlockRow}[4]{%
  \SFRowFill{#1}%
  \multicolumn{#2}{@{}l@{}}{\hspace*{4pt}\textcolor{black}{\sffamily\bfseries #3}%
    \hspace{6pt}{\itshape\color{black}#4}}\\}

%% file: evidence/responder-pairs.tex
\newcommand{\SFBareVL}{\BenchScore{61.04} & \BenchScore{83.76} & \BenchScore{54.56} & \BenchScore{59.48}}
\newcommand{\SFMonitoredVL}{\BenchScore{62.68} & \BenchScore{84.00} & \BenchScore{55.30} & \BenchScore{60.89}}
\newcommand{\SFBareOmni}{\BenchScore{65.71} & \BenchScore{86.16} & \BenchScore{56.77} & \BenchScore{57.64}}
\newcommand{\SFMonitoredOmni}{\BenchScore{67.49} & \BenchScore{86.40} & \BenchScore{57.63} & \BenchScore{59.12}}
\newcommand{\SFPairRange}{0.24--1.78}
\newcommand{\SFPairOVGain}{0.74}
\newcommand{\SFPairOVLoss}{11}

%% file: evidence/pool.tex
\newcommand{\SFOVOWriteScore}{70.61}

\newcommand{\SFStreamBScore}{86.40}

\newcommand{\SFStreamBHits}{2,160}

%% file: evidence/ovobench.tex
\newcommand{\SFOVOPeakScore}{72.12}
\newcommand{\SFOVOPeakFAR}{56.89}

%% file: evidence/budget.tex
\newcommand{\SFBudgetODVScore}{72.67}

\newcommand{\SFBudgetSpeedup}{3.53}

%% file: evidence/stage1.tex
\newcommand{\SFSftMeans}{%
Cross-entropy & 66.11\,$\pm$\,0.85 & 64.44\,$\pm$\,0.50 & 87.58\,$\pm$\,0.09 & 41.27\,$\pm$\,0.80 & 11.25\,$\pm$\,1.62\\
\Head{Full SFT} & 65.06\,$\pm$\,1.36 & 64.08\,$\pm$\,1.24 & 87.10\,$\pm$\,0.30 & 39.24\,$\pm$\,1.40 & \Number{5.90}\,$\pm$\,1.77\\
\quad $-$ class weights & 66.33\,$\pm$\,1.11 & 63.08\,$\pm$\,2.94 & 87.11\,$\pm$\,0.34 & 39.76\,$\pm$\,1.38 & 9.62\,$\pm$\,1.73\\
}

%% file: evidence/monitor-budgets.tex
\newcommand{\SFVisualTiming}{44.4}
\newcommand{\SFVisualPA}{68.0}
\newcommand{\SFVisualODV}{72.4}
\newcommand{\SFSeriesOVO}{%
\BudgetBar{0}{76.6658}{0.0000}{76.7}{72.1}%
\BudgetBar{1}{25.3020}{0.0000}{25.3}{72.3}%
\BudgetBar{2}{22.1039}{0.0000}{22.1}{72.0}%
}
\newcommand{\SFSeriesBT}{%
\BudgetBar{0}{73.5691}{0.0000}{73.6}{78.1}%
\BudgetBar{1}{31.4023}{0.0000}{31.4}{78.6}%
\BudgetBar{2}{25.6571}{0.0000}{25.7}{78.0}%
}
\newcommand{\SFSeriesStream}{%
\BudgetBar{0}{83.5281}{0.0000}{83.5}{86.4}%
\BudgetBar{1}{25.7044}{0.0000}{25.7}{86.6}%
\BudgetBar{2}{20.7830}{0.0000}{20.8}{86.3}%
}
\newcommand{\SFSeriesOVBench}{%
\BudgetBar{0}{19.7167}{0.0000}{19.7}{64.6}%
\BudgetBar{1}{19.7167}{0.0000}{19.7}{64.8}%
\BudgetBar{2}{19.7167}{0.0000}{19.7}{64.8}%
}
\newcommand{\SFSeriesODV}{%
\BudgetBar{0}{52.4580}{0.0000}{52.5}{72.7}%
\BudgetBar{1}{52.4580}{0.0000}{52.5}{72.4}%
\BudgetBar{2}{52.4580}{0.0000}{52.5}{72.6}%
}
\newcommand{\SFSeriesTiming}{%
\BudgetBar{0}{58.5784}{53.6353}{58.6}{45.6}%
\BudgetBar{1}{57.4146}{52.5341}{57.4}{44.4}%
\BudgetBar{2}{58.2280}{53.3100}{58.2}{44.7}%
}
\newcommand{\SFSeriesPA}{%
\BudgetBar{0}{0.5709}{0.0000}{0.57}{64.0}%
\BudgetBar{1}{0.5208}{0.0000}{0.52}{68.0}%
\BudgetBar{2}{0.6076}{0.0000}{0.61}{73.0}%
}
\newcommand{\SFSeriesPVQA}{%
\BudgetBar{0}{15.0553}{1.6280}{15.1}{53.8}%
\BudgetBar{1}{15.2573}{1.9168}{15.3}{55.7}%
\BudgetBar{2}{16.9865}{1.9644}{17.0}{56.4}%
}
\newcommand{\SFSeriesViSpeak}{%
\BudgetBar{0}{44.9695}{31.0689}{45.0}{3.24}%
\BudgetBar{1}{50.6553}{37.1423}{50.7}{3.22}%
\BudgetBar{2}{51.5230}{38.1023}{51.5}{3.22}%
}
\newcommand{\SFRaggedTriton}{(4,64.21) (8,89.94) (16,159.37) (32,303.7) (64,628.43)}
\newcommand{\SFRaggedBatch}{(4,105.17) (8,191.54) (16,350.26) (32,675.21) (64,1323.01)}

%% file: evidence/response-audit.tex
\newcommand{\SFAuditBarePA}{45.00}
\newcommand{\SFAuditBareOVO}{30.04}
\newcommand{\SFAuditOvoRows}{%
Qwen3-VL-8B-Instruct alone & 23.95 & 50.25 & 15.92 & 30.04 & 244 & 1,441\\
S1 calls only (diagnostic) & 25.00 & 45.36 & 28.65 & 33.00 & 206 & 757\\
S1 + Qwen3-VL-8B-Instruct & 25.00 & 36.32 & 28.65 & 29.99 & 161 & 589\\
S1 + Qwen3-VL-4B-Instruct & 25.00 & 44.24 & 28.10 & 32.44 & 198 & 726\\
}

%% file: evidence/xstream-schedule.tex
\newcommand{\NominalHitRate}{50.12\%}

\newcommand{\GapTwo}{14}
\newcommand{\GapFive}{347}
\newcommand{\GapTen}{637}
\newcommand{\GapFifteen}{471}
\newcommand{\GapTwenty}{221}
\newcommand{\GapMore}{288}

%% file: figures/caption-X.tex
\begingroup
\captionsetup{format=plain,labelfont={rm,md},labelsep=period}
\SFfig[.96\linewidth]{stream-X}{fig:overview}{%
StreamFork encodes each update of a live stream once into a shared context and gives every active request a private branch. At 32.8\,s, four requests on the same stream read this context in parallel, each with its own decision type: Trigger (alert now?), Choice (sound type?), Verify (on the tracks?) and Score (how close?). Colors match each request to its event on the timeline, and the surrounding clips show the same four decision types in other videos.}
\endgroup

%% file: sections/intro.tex
\SFsection{Introduction}\label{sec:intro}

Streaming video assistants observe a live stream and respond while
events unfold, using only the frames seen so far and, when available,
the accompanying audio \citep{online,roma}. They support interactive
live broadcasts \citep{livestar}, hands-free task guidance
\citep{egovoice} and personal memory aids \citep{egolife,sember}.
Unlike an offline model, which reads a complete recording with the
question in hand, a streaming assistant must decide at every update
whether to stay silent, record what it sees for later questions or
reply to a pending request. These decisions recur at every update,
whereas replies are rare. The efficiency of a streaming assistant is
therefore determined mainly by the \emph{cost of waiting} rather than
the cost of answering.

A common design makes these decisions with the answer generator
itself. OneStreamer \citep{onestreamer}, for example, runs its
autoregressive generator at every update to emit a control token for
waiting, recording or replying. On OmniMMI-PA \citep{omnimmi},
OneStreamer-4B made 29,955 generator calls to deliver 377 replies to
200 requests. On a ProactiveVideoQA subset, its service time exceeded
the 500\,ms frame interval on 90.19\% of updates, so the assistant
falls behind the stream it is meant to follow. This exposes the first
problem: \emph{every decision to wait costs a call to the answer
generator}, although it is only a choice among a few predefined
options that a single forward pass can score without generating text.

Separate monitors reduce generator calls for a single request
\citep{streambridge,bliplivejev}, but several requests often watch the
same stream \citep{ipibench}. In \Fig{fig:overview}, one user asks for
an alert when the whistle sounds and another when the train comes into
view. The second request needs its own decision at every update but
brings no new frames or audio to encode. Running one monitor per
request re-encodes the same observation for every request, so the
monitoring cost grows with the number of requests. Scoring all requests
in one joint pass removes this redundancy but lets later prompts attend
to earlier ones \citep{videojev}, so adding the whistle request could
change when the train is reported. Concurrent requests thus pose a
second problem: \emph{sharing each observation across requests without
letting their decisions interfere}.

To this end, we present \textbf{StreamFork}, a dual-system framework
for parallel streaming video reasoning. A lightweight monitor
(System~1) makes all waiting decisions, and a frozen responder
(System~2) is called only to record an event, verify a cue or reply.
StreamFork addresses both problems and reduces the cost of waiting in
three ways. The monitor reads
each decision from the output-head logits of its option labels
\citep{visualjev}, so a decision requires one forward pass and no
decoding. The responder runs on demand rather than at every update.
Each update is encoded once into a bounded key-value cache shared by
all active requests. To read this cache for many requests in one pass,
we propose \textbf{AV-Fork Attention}, which gives each request a
temporary private branch and packs all branches without padding
\citep{flide}. In exact arithmetic, each request receives the same
scores as in a separate pass over the same cache.

Fast decisions also require correct timing, since a single observation
rarely separates an event's onset from its precursors. StreamFork
accumulates evidence for each request with a cumulative-sum (CUSUM)
rule \citep{page}. We train the monitor first on step-level decisions
and then on complete episodes with a differentiable first-hitting-time
objective \citep{indid}, which teaches it when to send the first alert.

Our contributions are as follows.
\begin{itemize}
  \setlength{\itemsep}{2pt}
  \setlength{\parsep}{0pt}
  \item We show that, in generator-driven proactive streaming, most
  calls are spent on waiting rather than answering, and we propose
  StreamFork, which separates decoding-free monitoring by System~1 from
  on-demand generation by a frozen System~2.
  \item We design AV-Fork Attention, which lets concurrent requests
  share each encoded update through private branches while, in exact
  arithmetic, preserving the scores each request would receive alone.
  \item With a visual 4B monitor, StreamFork improves all four proactive
  benchmarks while calling OneStreamer-4B 41.4\% to 99.4\% less often,
  and raises first-alert accuracy on OmniMMI-PA from 50.5\% to 64.0\%.
  It reduces service time per update by $\SFBudgetSpeedup\times$ on a
  ProactiveVideoQA subset, and shared encoding makes monitoring
  $\SFMonitorSpeedup\times$ faster with 16 concurrent requests.
\end{itemize}

%% file: sections/related.tex
\SFsection{Related Work}\label{sec:related}

\Lead{Streaming Video Understanding and Proactive Response}
An event can leave a sliding window \citep{attention} before a user asks
about it \citep{online,mmduet,sember,proactegomem}. Models group frames into events \citep{streamforest}, retain
selected tokens \citep{streammem,infinipotv} or summarize them with
prototypes \citep{protokv}. OmniMem allocates separate budgets to
audio and video \citep{omnimem}. For pending requests, the model must
also decide whether the evidence warrants a reply \citep{streamov} and
whether it has already answered \citep{bliplive,liveprobench}.
For example, \emph{Standby} signals incomplete evidence in OneStreamer
\citep{onestreamer} and the continuation of an already reported event
in BLIP-Live-Jev \citep{bliplivejev}. An alert that answers one request may duplicate an earlier reply to
another. StreamFork keeps a separate history for each request. Building on training over complete interactions
\citep{mmduet2,streampro,bliplivejev}, we use differentiable change
detection \citep{indid} to learn when to send the first alert.

\begin{table}[!t]
\centering
\SFTabFont\fontsize{8.5}{10.8}\selectfont
\setlength{\tabcolsep}{2.35pt}
\newcommand{\RelatedModel}[2]{\hyperlink{cite.#1}{\textcolor{black}{#2}}}
\renewcommand{\arraystretch}{1.12}
\begin{tabular*}{\linewidth}{@{\extracolsep{\fill}\hspace{4pt}}lllllcc@{\hspace{4pt}}}
\toprule
\multirow{2}{*}{\Head{Method}} &
\multirow{2}{*}{\Head{Input}} &
\multirow{2}{*}{\Head{Decision}} &
\multirow{2}{*}{\Head{Mechanism}} &
\multirow{2}{*}{\Head{Context}} &
\multicolumn{2}{c@{}}{\Head{Multiple queries}} \\
\cmidrule(l){6-7}
 & & & & & \Head{One pass} & \Head{Isolated} \\
\midrule
\RelatedModel{onestreamer}{OneStreamer} & Live V & Record or reply & Control tokens & Frames and captions & --- & --- \\
\RelatedModel{streamov}{StreamOV} & Live AV & When to reply & Hidden-state trigger & Compressed evidence & --- & --- \\
\RelatedModel{watchweave}{WatchWeave} & Live V & When to notify & Event transitions & Notification history & --- & $\times$ \\
\RelatedModel{bliplivejev}{BLIP-Live-Jev} & Live V & When to reply & Three action scores & Past actions and replies & --- & --- \\
\ThinRule
\RelatedModel{visualjev}{Visual Jev} & Image & Choose an option & Token logits & Image prefix & $\checkmark$ & $\checkmark$ \\
\RelatedModel{robojev}{RoboJev} & Video & Judge success & Binary score & Sampled frames & --- & --- \\
\RelatedModel{delovi}{DeLoVi-S} & Captions & Rank clips & Relevance scores & Clip captions & --- & --- \\
\RelatedModel{videojev}{VideoJev (Cached)} & Video & Select span or option & Candidate scores & Video prefix & $\times$ & $\checkmark$ \\
\RelatedModel{videojev}{VideoJev (Joint)} & Video & Select span or option & Candidate scores & Video prefix & $\checkmark$ & $\times$ \\
\RelatedModel{flide}{Flide} & Tokens & Choose an option & State forking & Shared prefix tree & $\checkmark$ & $\checkmark$ \\
\ThinRule
\SFRowFill{SFHeaderFill}
\Head{StreamFork} & Live V or AV & Record or reply & Option scores, CUSUM & AV cache, query history & $\checkmark$ & $\checkmark$ \\
\bottomrule
\end{tabular*}
\caption{Streaming and decision models. V denotes video and AV adds audio.
One pass scores queries together. Isolation hides other prompts.
We assess WatchWeave's response proposer. Dashes mean unreported or inapplicable.}
\label{tab:related}
\end{table}

\Lead{Jev-Style Decision Models and Multi-Query Inference}
Jev-style models score candidate decisions \citep{jev} to judge
task success \citep{robojev}, rank clips \citep{delovi} or select
a response \citep{bliplivejev}. Multiple requests can rely on the
same evidence \citep{ipibench,alive}. PIVOT tests shared memory
\citep{pivot}, while WatchWeave considers active requests together
\citep{watchweave}. Caching a common prefix saves computation
\citep{paged,sglang,hydragen}. How queries read it determines
whether they influence one another (\Tab{tab:related}).
VideoJev's Cached mode scores queries separately. Its Joint mode
scores them together but lets later queries read earlier prompts
\citep{videojev}. Visual Jev batches isolated queries over one image
\citep{visualjev}, and Flide gives each query a private branch over
a shared prefix \citep{flide}. StreamFork applies this isolation to a
cache that changes as new audio and video arrive.

%% file: sections/method.tex
\SFsection{Method}\label{sec:method}

A streaming assistant must decide what to remember and when to respond as each update arrives.

\subsection{One update, multiple decisions}
One request may need a reply while another still needs monitoring (\Fig{fig:rules}).

At time $t$, the monitor (System~1) receives an update $\Delta_t$
containing frames, audio chunks and aligned text. Requests enter as
users submit them and leave on completion or cancellation. The monitor
knows neither the stream duration nor the target response windows.
It encodes $\Delta_t$ once and adds it to a shared cache. Each
decision reads the resulting snapshot $P_t$ through a private
\emph{branch} (\Fig{fig:pipeline}).

\SFtallfig{08-pipeline}{fig:pipeline}{One update, independent decisions.
System~1 commits $\Delta_t$ once. Colored cells show the keys each
branch can read. The branches expire after the read. The controller keeps
each request's history and decides whether to call System~2.}

\begingroup
\setlength{\abovedisplayskip}{6pt plus 1pt minus 1pt}
\setlength{\belowdisplayskip}{6pt plus 1pt minus 1pt}
Two requests and a memory writer use three branches. A verifier
adds a fourth. For $B_t$ branches the monitor encodes the update
once and performs $B_t$ reads. The frozen responder (System~2)
runs on demand. Including any frames revisited at question time,
the total model cost is
\begin{equation}
  C_{\mathrm{total}} =
  \underbrace{\sum_t \bigl[C_{\mathrm{encode}}(t)
      + C_{\mathrm{score}}(t,B_t)\bigr]}_{\text{System~1 (every update)}}
  + \underbrace{\vphantom{\sum_t}C_{\mathrm{probe}} + C_{\mathrm{write}}
      + C_{\mathrm{reply}}}_{\text{System~2 (on demand)}}.
  \label{eq:cost}
\end{equation}
A probe asks System~2 whether to speak. A probe followed by a reply counts as two calls.
Each includes visual processing because the two systems have separate encoders and caches.

\endgroup
\newpage
\setlength{\parskip}{3.7pt plus .7pt minus .6pt}
\setlength{\textfloatsep}{11.5pt plus 2pt minus 2pt}
\fontsize{10.05}{12.06}\selectfont
\subsection{Bounded streaming state}\label{sub:state}
Every branch reads $P_t$, so a growing cache would make even silent
updates increasingly costly. Adapting StreamingLLM \citep{attention},
we pin $C_{\rm sys}$ prompt slots in the key and value (KV) cache
and reserve $C_v$ for video, $C_a$ for optional audio and $C_w$
for working text $W_t$. Each media ring evicts its oldest tokens
independently, so an audio burst cannot displace a frame. We replace
$W_t$ only when its hash changes. The bound excludes branch
activations, request histories, external archives and the responder cache.

Reusing a slot also requires updating its position. Rotary embeddings
use the incoming token's media time and retain spatial coordinates
for patches. Audio positions span a chunk, but even its first
embedding can depend on the last sample. We expose the chunk only
at its end. The valid slots after eviction and insertion form $P_t$.

\subsection{AV-Fork Attention}\label{sub:fork}
All active requests can now read the same snapshot $P_t$. Simply
concatenating their prompts would let later requests attend to
earlier ones. Following Flide \citep{flide}, we pack
$L=\sum_b L_b$ suffix tokens without padding or separators, but
start each suffix at the same logical position after $P_t$. GPU
metadata maps tokens to branch $b$ and local position $i$. At
each layer a block-sparse Triton kernel exposes only
\begin{equation}
  \mathcal K_t(b,i)=P_t\cup\{(b,j):1\le j\le i\}.
  \label{eq:mask}
\end{equation}
Thus a token can attend to the shared snapshot and to its own
branch up to and including its current position. We mask the other
branches before softmax. We discard branch keys and values after
the read so that the next update contains no private prompts.

In exact arithmetic, each branch matches a separate pass over the
same post-eviction snapshot
(\hyperref[prop:isolation]{Proposition~\ref*{prop:isolation}}).
A new branch can read earlier observations that a fresh monitor
would miss. Rounding can still change a decision near its threshold
(\App{app:overlap}).

\clearpage
\fontsize{10.25}{12.65}\selectfont
\setlength{\parskip}{5pt plus .5pt minus .5pt}
\subsection{Reading options without decoding}\label{sub:primitives}
To decide whether to call System~2, the controller needs only the
option scores. Following Visual Jev \citep{visualjev}, we assign
each option a distinct single-token label. We project the branch's
final hidden state $h_t(b)$ onto the rows $w_a$ of the frozen
output head for the allowed labels $\mathcal A(b)$,
\begin{equation}
  z_a=w_a^\top h_t(b), \qquad
  p_t(a\mid b)=\frac{\exp z_a}{\sum_{u\in\mathcal A(b)}\exp z_u}.
  \label{eq:readout}
\end{equation}
Each branch normalizes its own scores without sampling a label
or feeding it back.

\emph{Trigger} distinguishes no relevant evidence (\emph{Silent}),
an emerging cue (\emph{Precursor}) and the start of the requested
event (\emph{Onset}). To compare onset with both reasons for waiting,
we use the log odds
\[
  \ell_t=z_{\rm on}-\log\bigl(\exp z_{\rm sil}+\exp z_{\rm pre}\bigr).
\]
The level-two verifier (L2) checks whether the requested condition
holds through a binary \emph{Noul} decision. For memory writes,
\emph{Choice} returns a distribution over actions. For ordered levels,
\emph{Score} returns their expectation.

\subsection{From evidence to an alert}\label{sub:harness}
A single observation may not distinguish an event's onset from
its precursors. To reduce premature alerts, the controller accumulates
evidence across successive observations. For each request, it
maintains a baseline for the onset log odds $\ell_t$, a running
sum, the last reply time and an observation buffer.
With $q$ implicit and $t$ indexing monitored updates, we initialize
$m_0=\min(0,\ell_1)$ and $G_0=0$ and apply a cumulative sum
(CUSUM) rule \citep{page},
\begin{equation}
  m_t=(1-\alpha)m_{t-1}+\alpha\min(0,\ell_t),\qquad
  \widetilde G_t=\max\{0,G_{t-1}+\ell_t-m_{t-1}-\delta\}.
  \label{eq:cusum}
\end{equation}
Here $\alpha$ controls adaptation and $\delta$ discounts small
fluctuations. Once the cooldown $\tau_{\rm cool}$ expires,
$\widetilde G_t\geq\theta$ proposes a reply and resets $G_t$ to
zero. Otherwise $G_t=\widetilde G_t$.

Where enabled, L2 can reject a proposal even after the reset.
A one-shot request ends with its first reply. For counts and
procedure steps, the same event can remain visible after a reply.
The controller waits for a new rise in onset probability and can ask
System~2 to verify it. This probe scores silence, standby and
response without decoding an answer (\App{app:policy}).

\subsection{Recording and retrieving evidence}\label{sub:modes}
A request to recall the past arrives too late to guide the original
recording. We separate what the monitor saves as the stream arrives
from what it retrieves once it knows the question.

For history recall (HR), we keep OneStreamer's hierarchical bank
$\mathcal M_t$ of captions and summaries \citep{onestreamer}.
At $f_w$ Hz, \emph{WriteGate} applies Choice to the last frame
of each update without seeing the question. \emph{Skip} advances
the visual window without generation. \emph{Light} and \emph{Full}
call the same frozen captioner.

When a recall question arrives, the responder reads the bank and
up to 16 recent frames. A caption call can return silence, and a
skipped frame can still appear in the recent window (\Fig{fig:hr-trace}).

At forward checkpoints and for real-time perception (RTP), Trigger
ranks up to $N_{\rm cand}$ uniformly sampled frames using the question.
At a forward checkpoint we reserve eight recent slots and retrieve
up to eight earlier frames from a separate 1\,Hz archive. We prefer
peaks at least two seconds apart and fill remaining slots by score
(\Fig{fig:peak-trace}). For RTP we keep the top frame in each of
$N_{\rm keep}$ temporal bins, breaking ties in favor of earlier frames.
If all candidates fit, we keep them all.

%% file: sections/training.tex
\clearpage
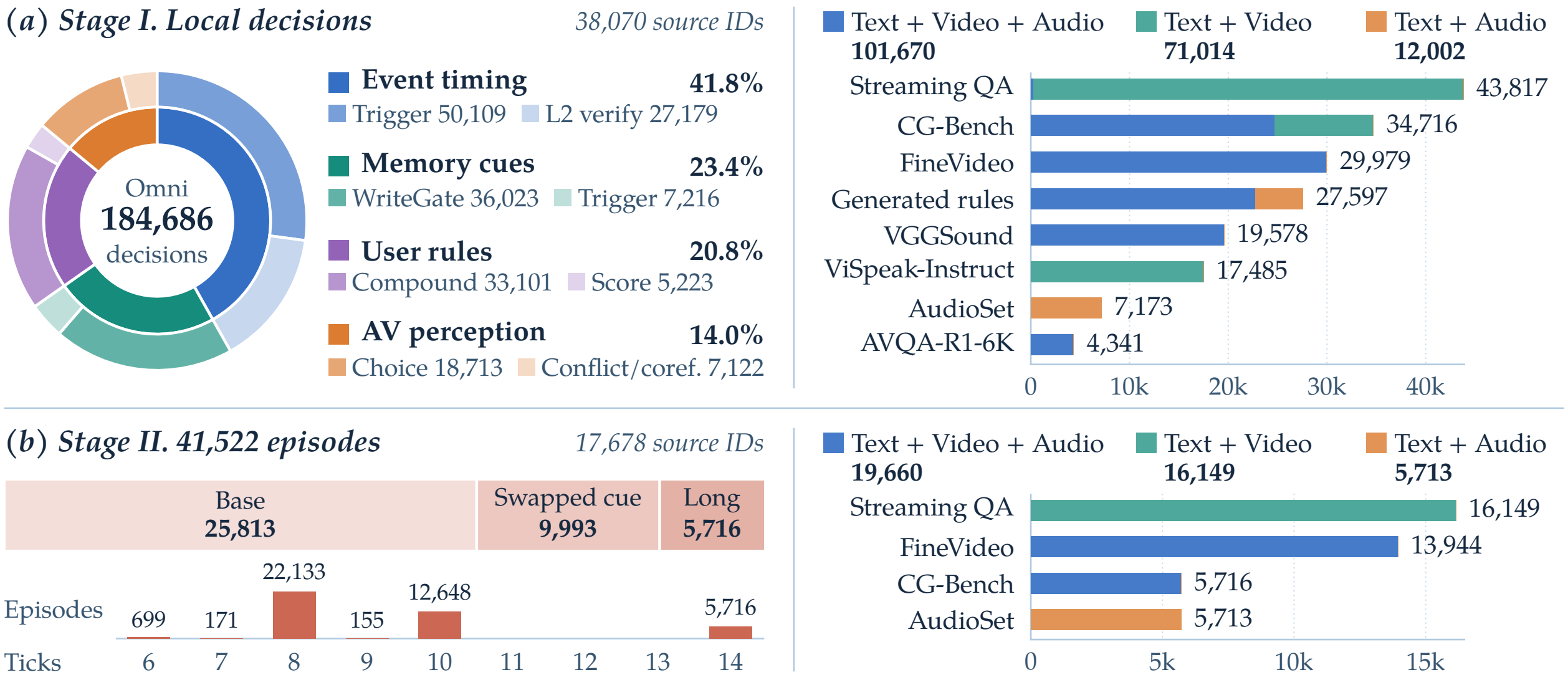
\begin{figure}[!t]
\centering\setlength{\parskip}{0pt}
  \resizebox{\linewidth}{!}{\begin{minipage}{475bp}\centering
    \renewcommand{\rmdefault}{qpl}\rmfamily
    \renewcommand{\textbf}[1]{{\bfseries #\linewidth}}%
    \setlength{\parskip}{0pt}\input{figures/03-training-data.tex}\par
  \end{minipage}}
\caption{Omni training data. The rings show tasks and decision types.
Every example has a text instruction. Bar colors indicate the modalities
available before dropout.}
\label{fig:training}
\end{figure}
\SFsection{Training}\label{sec:training}

The monitor must recognize a cue over a short interval and decide
when the accumulated evidence warrants a reply. These objectives can
disagree. A monitor may assign its highest score to the correct
moment yet cross the alert threshold earlier. We train local decisions
in Stage~I, then tune the timing of the first alert over complete
episodes in Stage~II.

\subsection{Supervision from multimodal streams}
We pair each instruction with video, audio or both for the 30B Omni
monitor (\Fig{fig:training}). For the visual 4B monitor, we retain
requests answerable from frames and remove the audio. To distinguish
an event from its precursors, we sample observations on both sides of
its onset while holding the request fixed. We also pair the same
frames with their original or a shifted soundtrack to teach the
monitor to detect conflicts. We split the data by source
(\App{app:data}).

\subsection{Stage I. Step-level supervision}\label{sub:objectives}
The decision in \Eq{eq:readout} should stay the same when the options
change order. During supervised fine-tuning (SFT), we score each
example twice, once in its original order and once after a cyclic
shift. We align the two distributions by meaning and penalize their
disagreement with a symmetric KL term (RD-SKL) adapted from R-Drop
\citep{rdrop}. Class-weighted cross-entropy rewards correct decisions.
Calibration terms account for the confidence of those decisions,
which determines how quickly evidence accumulates in \Eq{eq:cusum}.

\subsection{Stage II. Episode tuning for temporal integration}
An alert at time $t$ can be the first only if the monitor has waited
at every earlier step. We turn the onset log odds $\ell_t$ into a
differentiable stopping rule \citep{indid}. Starting at $G^{\rm tr}_0=0$,
we compute
\begin{equation}
  G_t^{\rm tr}=\operatorname{softplus}_{\beta}
       (G_{t-1}^{\rm tr}+\ell_t-\delta_{\rm tr}),\quad
  h_t=\sigma\bigl(\gamma(G_t^{\rm tr}-\theta_{\rm tr})\bigr),\quad
  H_t=h_t\prod_{u<t}(1-h_u).
  \label{eq:stopping}
\end{equation}
Here $h_t$ is the probability of firing given no prior alert, and $H_t$
is the probability that the first alert occurs at $t$. The
first-hitting-time (FHT) objective rewards probability mass inside
the valid windows, $\sum_{t\in A}H_t$. When the event never occurs,
it rewards silence throughout the episode. We learn the drift and
threshold during tuning (\App{app:loss}). Inference uses the hard
threshold and running baseline in \Eq{eq:cusum} with separate calibration.

%% file: figures/03-training-data.tex
\begin{tikzpicture}[x=1bp,y=1bp,sf diagram,inner sep=0pt,
  every node/.append style={outer sep=0pt},
  detail/.style={font=\rmfamily\fontsize{7.6}{9}\selectfont,text=Slate}]
  \input{evidence/training.tex}
  \path[use as bounding box] (0,0) rectangle (474,206);
  \colorlet{task1}{SFWatch}
  \colorlet{task2}{SFChoice}
  \colorlet{task3}{SFScore}
  \colorlet{task4}{SFVerify}
  \colorlet{paired}{SFWatch!92}
  \colorlet{frames}{SFChoice!76}
  \colorlet{audio}{SFVerify!82}
  \newcommand{\sfCount}[1]{\pgfmathprintnumber[fixed,precision=0,assume math mode]{#1}}
  \draw[faint] (0,82)--(474,82);
  \draw[faint] (240,88)--(240,204) (240,2)--(240,76);

  \node[panel,anchor=west] at (0,199) {(a) Stage I. Local decisions};
  \node[anchor=east,font=\sfSmall\itshape,text=Slate] at (231,199)
    {\sfCount{\sfDataIDsI} source IDs};
  \newcommand{\sfWedge}[5]{%
    \filldraw[fill=#5,draw=white,line width=.85bp]
      (#3:#1) arc (#3:#4:#1) -- (#4:#2) arc (#4:#3:#2) -- cycle;}
  \foreach \family/\first/\nFirst/\second/\nSecond
    [count=\i,remember=\finish as \start (initially 90)] in \sfDataTasks {
    \edef\splitAngle{\fpeval{\start-360*\nFirst/\sfDataTotalI}}
    \edef\finish{\fpeval{\splitAngle-360*\nSecond/\sfDataTotalI}}
    \begin{scope}[shift={(46.5,139)}]
      \sfWedge{23}{34.5}{\start}{\finish}{task\i}
      \sfWedge{34.5}{45.5}{\start}{\splitAngle}{task\i!67}
      \sfWedge{34.5}{45.5}{\splitAngle}{\finish}{task\i!28}
    \end{scope}
    \begin{scope}[shift={(98.5,{181-25.5*(\i-1)})}]
      \fill[task\i] (0,-3.1) rectangle (6.2,3.1);
      \node[anchor=west,font=\sfPlot\bfseries] at (10,0) {\family};
      \node[anchor=east,font=\sfPlot\bfseries] at (132.5,0)
        {\pgfmathprintnumber[fixed,fixed zerofill,precision=1,assume math mode]
          {\fpeval{100*(\nFirst+\nSecond)/\sfDataTotalI}}\%};
      \node[detail,anchor=west] at (0,-10.5)
        {\textcolor{task\i!67}{\rule{5.3bp}{5.3bp}}\hspace{2bp}\first~\sfCount{\nFirst}%
         \hspace{4.5bp}\textcolor{task\i!28}{\rule{5.3bp}{5.3bp}}\hspace{2bp}\second~\sfCount{\nSecond}};
    \end{scope}
  }
  \node[detail] at (46.5,149) {Omni};
  \node[font=\rmfamily\bfseries\fontsize{10.6}{12}\selectfont] at (46.5,139)
    {\sfCount{\sfDataTotalI}};
  \node[detail] at (46.5,129) {decisions};

  \definecolor{EpisodePlum}{HTML}{8956AD}
  \definecolor{EpisodeSage}{HTML}{53833E}
  \definecolor{EpisodeCoral}{HTML}{C75C45}
  \colorlet{EpisodeInk}{Episode\SFEpisodePalette}
  \node[panel,anchor=west] at (0,71) {(b) Stage II. \sfCount{\sfDataTotalII} episodes};
  \node[anchor=east,font=\sfSmall\itshape,text=Slate] at (231,71)
    {\sfCount{\sfDataIDsII} source IDs};
  \foreach \kind/\n [count=\i,remember=\rightX as \leftX (initially 0)] in \sfDataGroups {
    \edef\rightX{\fpeval{\leftX+231*\n/\sfDataTotalII}}
    \pgfmathtruncatemacro{\shadeAmount}{14*\i+6}
    \fill[EpisodeInk!\shadeAmount!white] (\leftX,39) rectangle (\rightX,60);
    \draw[white,line width=.85bp] (\leftX,39)--(\leftX,60);
    \node[detail,text=FigInk] at ({(\leftX+\rightX)/2},54) {\kind};
    \node[font=\sfSmall\bfseries] at ({(\leftX+\rightX)/2},45) {\sfCount{\n}};
  }
  \draw[faint] (34,12)--(231,12);
  \node[detail,anchor=west] at (0,20) {Episodes};
  \node[detail,anchor=west] at (0,5) {Ticks};
  \foreach \ticks/\n in \sfDataLengths {
    \pgfmathsetmacro{\x}{44+22.1*(\ticks-6)}
    \node[detail] at (\x,5) {\ticks};
    \ifnum\n>0
      \edef\h{\fpeval{27*\n/\sfDataTotalII}}
      \fill[EpisodeInk!93!white] (\x-6.5,12) rectangle (\x+6.5,12+\h);
      \node[font=\sfTiny] at (\x,17.5+\h) {\sfCount{\n}};
    \fi
  }

  \newcommand{\sfSources}[6]{%
    \begin{scope}[shift={(312,#1)}]
      \foreach \both/\video/\sound in #2 {
        \foreach \x/\col/\name/\n in {
          -63/paired/{Text + Video + Audio}/\both,
           32/frames/{Text + Video}/\video,
          102/audio/{Text + Audio}/\sound} {
          \fill[\col] (\x,17.4) rectangle +(6.2,6.2);
          \node[anchor=west,font=\sfSmall] at (\x+8.5,20.5) {\name};
          \node[anchor=west,font=\sfSmall\bfseries] at (\x+8.5,11.1) {\sfCount{\n}};
        }
      }
      \pgfmathsetmacro{\baseY}{-11.1*(#4-1)-6}
      \foreach \k in {#6} {
        \draw[FigRule!70,densely dotted,line width=.4bp] (\k*#5,5)--(\k*#5,\baseY);
        \node[detail] at (\k*#5,\baseY-6.5) {\k k};
      }
      \node[detail] at (0,\baseY-6.5) {0};
      \draw[faint] (0,5)--(0,\baseY)--(132,\baseY);
      \foreach \src/\both/\video/\sound [count=\j from 0] in #3 {
        \pgfmathsetmacro{\y}{-11.1*\j}
        \node[anchor=east,font=\sfSmall] at (-5,\y) {\src};
        \edef\avEnd{\fpeval{#5*\both/1000}}
        \edef\vEnd{\fpeval{#5*(\both+\video)/1000}}
        \edef\full{\fpeval{\both+\video+\sound}}
        \edef\aEnd{\fpeval{#5*\full/1000}}
        \fill[paired] (0,\y-3.15) rectangle (\avEnd,\y+3.15);
        \fill[frames] (\avEnd,\y-3.15) rectangle (\vEnd,\y+3.15);
        \fill[audio] (\vEnd,\y-3.15) rectangle (\aEnd,\y+3.15);
        \node[anchor=west,font=\sfSmall] at (\aEnd+4,\y) {\sfCount{\full}};
      }
    \end{scope}}
  \sfSources{179}{\sfDataInputsI}{\sfDataSourcesI}{8}{3}{10,20,30,40}
  \sfSources{51}{\sfDataInputsII}{\sfDataSourcesII}{4}{8}{5,10,15}
\end{tikzpicture}

%% file: sections/experiments.tex
\clearpage
\SFsection{Experiments}\label{sec:experiments}

In this section, we evaluate how StreamFork affects monitoring costs, reply timing and answer quality.

\subsection{Experimental Setup}\label{sub:setup}
We run OneStreamer-4B \citep{onestreamer} at every update, then replay the
same stream with our Qwen3-VL-4B monitor \citep{qwenvl} calling it on demand.
OmniMMI-PA \citep{omnimmi} scores the first reply. OVO-Timing
\citep{onestreamer} matches replies to events within two seconds.
ViSpeak \citep{vispeak} grades timely answers and ProactiveVideoQA (PVQA)
\citep{pvqa} credits evidence accumulated within each window.
We use the official prompts with a local Qwen3-235B-A22B judge \citep{qwen}
for both.

For questions asked at fixed times, OVO-Bench \citep{ovo} tests recall,
perception and forward responding. StreamingBench \citep{streamingbench},
OVBench \citep{ovbench} and ODV-Bench \citep{streamforest} test real-time,
general and driving perception (\App{app:eval}). We score requests individually
and measure concurrency separately. We train only monitor adapters
(\App{app:data}). The Omni monitor \citep{qwenomni} uses the same adapter
with audio disabled (V) or enabled where available (AV).

\subsection{Main Results}\label{sub:main}
\input{sections/benchmark-matrix}

With the visual 4B monitor (\Tab{tab:main}B), StreamFork improved
all four proactive scores over our local OneStreamer-4B replay.
On OmniMMI-PA, early replies fell from 64 to 37 and first-alert
accuracy rose from 50.5\% to 64.0\% (\App{app:alerts}).
ViSpeak rose from 3.00 to 3.24 out of five. On PVQA, StreamFork
covered 114 more windows with 4,024 fewer replies. On OVO-Timing, it
missed 16 more events but produced 222 fewer unmatched replies,
raising mean $F_1$ from 42.14 to 45.60.

The AV monitor raised perception and memory scores by \SFPairRange{}
points for Qwen3-VL-8B and Qwen3-Omni-30B-A3B (\Tab{tab:main}A and C).
On OmniMMI-PA, the Omni responder's native prompt raised first-alert
accuracy from 49.5\% with a forced prefix to 70.0\%. Capping generation
at the prefix run's token count gave 58.5\% (\App{app:delivery}).
We next isolate the monitor's contribution.

\clearpage
\subsection{Ablation}\label{sub:ablations}
\Lead{Frame selection}
We kept the eight most recent frames on OVO-Bench and varied
the other eight. Uniform sampling from the past gave 70.51\%
overall, close to \SFOVOWriteScore\% with recent frames alone.
Selecting earlier frames by Trigger score raised forward
responding accuracy from 52.06\% to \SFOVOPeakFAR\%
(\Tab{tab:ovo-frames}). The largest gain came from questions about
clues (CRR). Recent-16 still answered three more step questions
(SSR) correctly than Peak-8. The comparison covers 1,567 checkpoints
on 134 videos.

\begin{ResultTable}
\renewcommand{\arraystretch}{1.22}
\begin{tabular*}{\linewidth}{@{\extracolsep{\fill}\hspace{4pt}}lccccc@{\hspace{4pt}}}
\toprule
\SFRowFill{SFHeaderFill}
\Head{Frame selection} &
\Head{CRR} & \Head{SSR} & \Head{REC} & \Head{FAR} & \Head{Overall} \\
\midrule
A. Recent-16 & 49.58 & \SFbest{73.77} & 33.67 & 52.34 & 70.61\\
B. Recent-8 + Uniform-8 & 48.75 & 72.18 & 35.24 & 52.06 & 70.51\\
C. Recent-8 + Peak-8 & \SFbest{60.83} & 73.29 & \SFbest{36.53} & \SFbest{56.89} & \SFbest{72.12}\\
\bottomrule
\end{tabular*}
\captionof{table}{OVO-Bench accuracy (\%). Rows B and C give the responder
the same number of frames at every forward active responding (FAR)
checkpoint. REC measures counts. Non-FAR predictions are unchanged.}
\label{tab:ovo-frames}
\end{ResultTable}

\Lead{Stage I}
Trigger also guides live alerts. Its decisions should survive
a change in the order of the options. We measure how often such
a change flips the predicted label. Across three seeds, full SFT cut flips from
11.25\% to 5.90\% versus cross-entropy, though the score fell from
66.11 to 65.06 (\Tab{tab:ablation}). Removing RD-SKL raised flips
most (5.00\% to 17.94\%). Removing class weights improved the
score but lowered Trigger $F_1$.

\begin{ResultTable}
\ifdefined\StreamVersion
  \renewcommand{\arraystretch}{1.12}
\else
  \renewcommand{\arraystretch}{1.23}
\fi
\begin{tabular*}{\linewidth}{@{\extracolsep{\fill}}lccccc@{}}
\toprule
\Head{SFT objective} & \Head{Score $\uparrow$} & \Head{Trigger $F_1$ $\uparrow$}
& \Head{L2 AUC $\uparrow$} & \Head{WriteGate $\uparrow$} & \Head{Flip (\%) $\downarrow$} \\
\midrule
\SFBlockRow{SFRowMain}{6}{(a)}{Mean $\pm$ sample standard deviation across three training seeds}
\SFSftMeans
\ThinRule
\SFBlockRow{SFRowOther}{6}{(b)}{Zero-shot reference and ablations at one fixed training seed}
Zero-shot & 34.68 & 55.34 & 69.31 & 31.30 & 20.69\\
\Head{Full SFT} & 64.25 & 63.14 & 86.85 & 37.99 & \Number{5.00}\\
\quad $-$ RD-SKL & 65.05 & 62.02 & 88.27 & 41.54 & 17.94\\
\quad $-$ Brier & 64.63 & 63.87 & 87.78 & 43.50 & 5.56\\
\quad $-$ CORA & 64.38 & 64.73 & 87.65 & 42.32 & 6.50\\
\quad $-$ Brier \& CORA & 63.23 & 61.48 & 86.51 & 37.40 & 9.38\\
\bottomrule
\end{tabular*}
\captionof{table}{Stage~I on 1,600 development examples. Score selects the
4B checkpoint. WriteGate measures action accuracy and Flip measures
sensitivity to option order. All metrics use a 0--100 scale.}
\label{tab:ablation}
\end{ResultTable}

\Lead{Stage II}
Stable local decisions can still trigger early alerts.
We first held the SFT + FHT scores fixed and varied the stopping rule.
Acting when $p_{\rm on}$ reached 0.5 gave 87 hits and 13 false alarms.
Accumulating evidence with CUSUM gave 85 hits and two false alarms
before recalibration.

\ResultGraphic{episode-tuning}{fig:timing-ablation}{%
First alerts on 321 positives at two false alarms on 191 negatives.
Delay averages over hits. Checkpoint selection used 133 of these 512 development episodes.}

We then fixed CUSUM drift and matched false alarms on negatives
to isolate episode tuning (\Fig{fig:timing-ablation}). After full
SFT, tuning raised timely alerts from 55 to 89 and cut delay by
0.74\,s on the 39 shared hits. It also raised early alerts from
16 to 37. The same trade-off held without class weights.

\input{sections/audio-controls}
\input{sections/efficiency}

%% file: sections/benchmark-matrix.tex
\begin{ResultTable}
\centering
\SFtbl\setlength{\tabcolsep}{1.28pt}
\ifdefined\StreamVersion
  \fontsize{8.85}{10.95}\selectfont
  \renewcommand{\arraystretch}{1.21}
\else
  \fontsize{8.85}{11.1}\selectfont
  \renewcommand{\arraystretch}{1.22}
\fi
\newcommand{\BenchScore}[2][1]{%
  \pgfmathprintnumber[fixed,precision=#1,fixed zerofill,assume math mode]{#2}}
\def\SFStyleVL#1&#2&#3&#4\SFEndScores{%
  \def\SFStyledVL{#1 & #2 & #3 & \SFbest{#4}}}
\def\SFStyleOmni#1&#2&#3&#4\SFEndScores{%
  \def\SFStyledOmni{\SFbest{#1} & \SFbest{#2} & \SFbest{#3} & #4}}
\expandafter\SFStyleVL\SFMonitoredVL\SFEndScores
\expandafter\SFStyleOmni\SFMonitoredOmni\SFEndScores
\newcommand{\BenchMetric}[2]{\begin{tabular}[c]{@{}c@{}}%
  \Head{#1}\\[-1.4pt]{\fontsize{7.75}{9}\selectfont #2}%
  \end{tabular}}
\begin{tabular*}{\linewidth}{@{\extracolsep{\fill}}l@{\hspace{7pt}}lcccc@{\hspace{8pt}}cccc@{}}
\toprule
\multicolumn{2}{@{}c}{\SFkey{Configuration}} &
\multicolumn{4}{c}{\SFkey{Perception \& memory (\%)}} &
\multicolumn{4}{c@{}}{\SFkey{Proactive response}} \\
\cmidrule(r){1-2}\cmidrule(lr){3-6}\cmidrule(l){7-10}
\Head{Monitor (S1)} & \Head{Responder (S2)}
& \Head{OVO-B} & \Head{StreamB} & \Head{OVBench} & \Head{ODV-B}
& \BenchMetric{PVQA}{PAUC} & \BenchMetric{PA}{Acc. (\%)}
& \BenchMetric{OVO-T}{$F_1$} & \BenchMetric{ViSpeak}{Score / 5} \\
\midrule
\SFBlockRow{SFRowNeutral}{10}{A.}{Baselines without a separate monitor}
--- & Qwen3-VL-4B & 58.8 & 81.8 & 55.4 & 57.6 & 34.3 & 41.5 & 29.4 & 2.41 \\
\SFShadeAlternate
--- & Qwen3-VL-8B
 & \SFBareVL & --- & \BenchScore{\SFAuditBarePA} & \BenchScore{\SFAuditBareOVO} & --- \\
--- & Qwen3-Omni-30B-A3B
 & \SFBareOmni & --- & --- & --- & --- \\
\SFShadeAlternate
--- & VideoChat3-4B & 58.5 & 81.9 & 62.5 & 70.8 & 37.6 & 23.0 & 33.6 & 1.05 \\
--- & MOSS-VL-Realtime-11B & 70.2 & 82.9 & 53.7 & 63.9 & 47.2 & 66.0 & 38.5 & 2.48 \\
\SFShadeAlternate
--- & OneStreamer-4B & 72.1 & 86.9 & 66.8 & 71.3 & 48.7 & 50.0 & 41.6 & 2.87 \\
\midrule
\SFBlockRow{SFRowMain}{10}{B.}{StreamFork with different monitors and a fixed responder}
\SFShadeAlternate
Qwen3-VL-4B (V) & \multirow{3}{*}{OneStreamer-4B}
 & \BenchScore{\SFOVOPeakScore} & \BenchScore{\SFStreamBScore} & \BenchScore{64.61} & \SFbest{\BenchScore{\SFBudgetODVScore}}
 & \BenchScore{53.81} & \BenchScore{64.00} & \SFbest{\BenchScore{45.60}} & \SFbest{\BenchScore[2]{3.235}} \\
Qwen3-Omni-30B-A3B (V) &
 & \SFbest{\BenchScore{72.30}} & \SFbest{\BenchScore{86.56}} & \SFbest{\BenchScore{64.76}} & \SFVisualODV
 & \BenchScore{55.7375} & \SFVisualPA & \SFVisualTiming & \BenchScore[2]{3.2208} \\
\SFShadeAlternate
Qwen3-Omni-30B-A3B (AV) &
 & \BenchScore{71.99} & \BenchScore{86.28} & \SFbest{\BenchScore{64.77}} & \BenchScore{72.59}
 & \SFbest{\BenchScore{56.4275}} & \SFbest{\BenchScore{73.00}} & \BenchScore{44.72} & \BenchScore[2]{3.2217} \\
\midrule
\SFBlockRow{SFRowOther}{10}{C.}{StreamFork with a fixed audio-visual monitor and different responders}
\SFShadeAlternate
\multirow{3}{*}{Qwen3-Omni-30B-A3B (AV)} & Qwen3-VL-4B
 & \BenchScore{62.23} & \BenchScore{84.40} & \BenchScore{52.76} & \BenchScore{58.62}
 & \SFbest{\BenchScore{43.52}} & \BenchScore{73.00} & \SFbest{\BenchScore{32.44}} & \BenchScore[2]{2.9633} \\
 & Qwen3-VL-8B
 & \SFStyledVL
 & \BenchScore{36.51} & \SFbest{\BenchScore{74.00}} & \BenchScore{29.99} & \SFbest{\BenchScore[2]{3.0808}} \\
\SFShadeAlternate
 & Qwen3-Omni-30B-A3B
 & \SFStyledOmni
 & \BenchScore{51.835} & \BenchScore{70.00} & \BenchScore{33.129908} & \BenchScore[2]{2.815} \\
\bottomrule
\end{tabular*}
\captionof{table}{In A, Qwen3-VL-8B and Qwen3-Omni-30B-A3B are local baselines. Other scores in A come from \citet[Tables~8--15]{onestreamer}. Bold compares runs on the same clock in B and C. On PVQA in B this covers the two Omni monitors. On proactive tasks in C it covers the two VL responders (\App{app:delivery}).}
\label{tab:main}
\end{ResultTable}

%% file: sections/audio-controls.tex
\clearpage
\setlength{\parskip}{4.85pt plus .3pt minus .3pt}
\subsection{When does audio help?}\label{sub:audio}
Episode tuning increased both timely and early alerts. Can a
sound help the monitor distinguish an event from an earlier visual
cue? We ran the same Omni monitor on the same labeled examples
with video, audio or both. We first tested individual decisions,
then measured when the monitor sent its first alert.

\begin{ResultTable}
\setlength{\tabcolsep}{2.8pt}
\renewcommand{\arraystretch}{1.24}
\begin{tabular*}{\linewidth}{@{\extracolsep{\fill}\hspace{4pt}}lccccccc@{\hspace{4pt}}}
\toprule
 & \multicolumn{4}{c}{\SFkey{Local accuracy (\%)}} &
\multicolumn{3}{c@{}}{\SFkey{First alerts}}\\
\cmidrule(lr){2-5}\cmidrule(l){6-8}
\SFRowFill{SFHeaderFill}
\Head{Input} & \Head{Conflict} & \Head{Rules} & \Head{Trigger} &
\Head{WriteGate} & \Head{Timely} & \Head{Early} & \Head{Delay (s)}\\
\midrule
Video & 53.4 & 79.9 & 62.7 & 39.8 & 279 & 47 & \SFbest{1.22}\\
Audio & 60.9 & 80.5 & 64.1 & 40.0 & 215 & \SFbest{8} & 1.64\\
Video + audio & \SFbest{67.4} & \SFbest{88.9} & \SFbest{67.1} & \SFbest{43.5} & \SFbest{403} & 17 & 1.26\\
\bottomrule
\end{tabular*}
\captionof{table}{One frozen Omni monitor on 3,760 decisions and 622 positive
episodes. Each input gives three false alarms on the same 338 negatives.
Delay averages over timely alerts.}
\label{tab:av-binding}
\end{ResultTable}

\begingroup
\setlength{\baselineskip}{12.6pt}
Adding audio to video improved accuracy on all four tasks
(\Tab{tab:av-binding}). The largest gain came from detecting
conflicts between what the monitor saw and what it heard.
With false alarms matched on negative episodes, the share of timely
first alerts rose from 44.9\% to 64.8\% and early alerts fell from
47 to 17. Audio alone yielded the fewest early alerts but also the
fewest timely ones. To test whether the monitor relied on the
correspondence between the two tracks, we kept both inputs and
replaced one with a track from another clip. Across 200 positive
episodes, the onset probability reached 0.5 within the target window
in 93\% of the original clips, 78\% after replacing audio and 67\%
after replacing video (\App{app:audio}). We then asked whether these
cues could help a responder that cannot hear the audio. We replayed
PVQA twice with the same Omni monitor and OneStreamer-4B responder.
Both runs used the same video and subtitles and admitted only evidence
available at each update. Only the monitor's access to audio changed.

\ResultGraphic{audio-gains}{fig:public-av}{%
PVQA with the same responder and subtitle stream. Scores are cumulative PAUC at $\omega=0.5$.
Counts give requests with sound. The mean weights the four splits equally.}

On PVQA, adding audio helped most on WEB and lowered PAUC on VAD
(\Fig{fig:public-av}). The mean rose by 0.69 points, but the paired
95\% interval across source videos ranged from $-0.13$ to $+1.49$,
leaving the overall benefit uncertain. The monitor also made 4,102
more responder calls. More frequent calls give the system more
opportunities to answer on time, but also more chances to speak too
soon. On OmniMMI-PA, adding audio raised calls from 156 to 182.
The system delivered ten more timely alerts and 15 more early ones.
We matched false alarms on negative episodes in \Tab{tab:av-binding},
but the benchmark replay let each policy decide how often to call
the responder. On X-Stream Forward \citep{xstream}, we could also
change what the responder heard while keeping the call times fixed.
When we checked every second, giving audio only to the monitor
lowered the score on questions with a soundtrack. Letting the
responder hear the audio as well raised the score above the video-only
baseline (\App{app:xs-audio}). The extra calls on PVQA raise a broader
question. How much work does StreamFork save once we account for
both continuous monitoring and response generation?
\par\endgroup
\setlength{\parskip}{4pt plus .7pt minus .6pt}

%% file: sections/efficiency.tex
\clearpage
\subsection{From responder calls to service time}\label{sub:analysis}
To answer this question, we first count probes, replies and captions
separately because their costs differ (\Eq{eq:cost}). We then measure
the time per update for the full system, including the monitor.

\subsubsection{Waiting, probing and replying}
On OmniMMI-PA, the visual 4B monitor verified alerts itself, cutting
calls to OneStreamer-4B from 29,955 to 171 (\Tab{tab:calls}).
Even when we stopped the baseline at the first reply to each
request, StreamFork saved 98.9\% of calls.
Counting repeated events requires more checks.
On OVO-Timing, probes accounted for 91.6\% of the remaining calls.
This explains why its savings were the smallest of the four tasks.

\begin{ResultTable}
\renewcommand{\arraystretch}{1.18}
\begin{tabular*}{\linewidth}{@{\extracolsep{\fill}\hspace{4pt}}lccccc@{\hspace{4pt}}}
\toprule
 & \SFkey{OneStreamer-4B} & \multicolumn{4}{c@{}}{\SFkey{StreamFork}} \\
\cmidrule(lr){2-2}\cmidrule(l){3-6}
\SFRowFill{SFHeaderFill}
\Head{Benchmark} & \Head{Calls} & \Head{Probes} & \Head{Replies}
& \Head{Total calls} & \Head{Calls saved}\\
\midrule
OVO-Timing & 15,982 & 8,572 & 790 & 9,362 & \SFbest{41.4\%}\\
OmniMMI-PA & 29,955 & 0 & 171 & 171 & \SFbest{99.4\%}\\
ViSpeak & 5,417 & 1,683 & 753 & 2,436 & \SFbest{55.0\%}\\
PVQA & 237,218 & 3,862 & 31,852 & 35,714 & \SFbest{84.9\%}\\
\bottomrule
\end{tabular*}
\captionof{table}{Calls to OneStreamer-4B alone and with the visual 4B
monitor. A probe followed by a reply counts twice. The baseline
includes silent calls. PVQA histories span 64 turns for the baseline
and 32 for StreamFork.}
\label{tab:calls}
\end{ResultTable}

\SFfig{04-budget}{fig:budget}{OneStreamer-4B workload and scores.
(a) Caption or frame usage. (b) Share of baseline calls, with probes in
purple. On OmniMMI-PA, the 4B monitor used 0.57\% of baseline calls
(99.4\% fewer). On PVQA, only the Omni pair uses presentation
timestamps (\App{app:delivery}).}

On PVQA, audio raised calls from 36,193 to 40,295 (\Fig{fig:budget}b).
TV accounted for 2,541 of the extra calls. On memory tasks, audio
can instead help the monitor skip a write.

\subsubsection{Writing and retrieving evidence}
For questions that arrive later, the relevant cost is how often the
responder writes a caption before the user asks. On StreamingBench,
adding sound to the Omni monitor reduced the share of scheduled
caption calls from 25.7\% to 20.8\% at a cost of 0.28 accuracy
points. On OVO-Bench videos with history questions, Omni (AV)
used 25.7\% of caption opportunities and scored 78.0\% on recall.
These fractions count calls, including those that returned silence
(\Fig{fig:hr-trace}).

Retrieval shifts work to the monitor. In \Tab{tab:ovo-frames}, it
rescored 97,451 frames at the same responder budget as uniform
sampling. We next measure how much monitor time can be saved
when requests share the same observations.

\clearpage
\subsubsection{Sharing the observation and packing the reads}
We measure inference time on one NVIDIA H20 GPU in bfloat16. We first
isolate the monitor by varying the number of active requests.
With 16 watches, L2 and WriteGate, sharing the encoding across
all 18 branches cut monitor time per update from 1,885.4 to
225.6\,ms ($8.36\times$, \Fig{fig:scaling}a).

To isolate the cost of reading the cache, we share it in both runs. A padded batch extends every prompt to the longest one.
AV-Fork packs only the actual tokens and masks other branches.
With 16 similar watches, the two took 226.2 and 216.9\,ms, respectively.
A single 195-token rule among shorter prompts makes padding costly.
At 32 branches, packing cut median read time from 675.2 to 303.7\,ms
(\Fig{fig:scaling}b).

\SFfig{10-scaling}{fig:scaling}{Monitor time on one GPU.
(a) Each update includes encoding and $K+2$ branch reads.
(b) Both readers start from the same 1,110-token prefix. With
64 unequal branches, AV-Fork used 1,553\,MiB less peak memory.
The maximum total variation distance between paired option
distributions over this sweep was 0.0165.}

\Lead{End-to-end service}
In benchmark replays, most updates served one request.
Sharing saved 2,440 of 157,998 encodings (1.54\%, \App{app:overlap}).
On the PVQA subset in \Fig{fig:service}, we measure the time for monitoring, control
and serial generation from frame availability, excluding loading,
queueing and judging. Mean time per update fell from 1,046.8 to 296.6\,ms
($\SFBudgetSpeedup\times$). Padded batching averaged 295.3\,ms,
so the two readers were nearly tied. Both cut responder calls
by about 80\%, yet more than one in five updates still took
longer than the 500\,ms between frames. This comparison measures
service time per update, before any queueing delay.

\ResultGraphic{service-times}{fig:service}{%
PVQA service time over 6,197 updates, 103 requests and 51 videos. All runs use the same frames and 32-turn histories.
Both StreamFork readers share S1 keys and values and make 252 probes. The dashed line marks the 500\,ms frame interval.}

%% file: sections/conclusion.tex
\SFsection{Conclusion}\label{sec:conclusion}
We presented StreamFork, a system for deciding what to remember and
when to respond in streaming video question answering, with audio as an optional input.
Its monitor encodes each update once and uses AV-Fork Attention
to evaluate active requests in parallel without mixing their prompts.
Episode tuning teaches the monitor when the evidence accumulated
for each request warrants a first alert.
StreamFork improved scores on all four proactive benchmarks while
calling the frozen OneStreamer-4B responder less often, and shared
encoding reduced monitoring time in separate concurrency tests.
Together, these results show how a single assistant can follow a
scene continuously and decide independently when to answer each request.

%% file: sections/appendix.tex
\appendix
\input{sections/appendix-style}
\SFappendixcontents
\begingroup
\ifdefined\StreamVersion
  \fontsize{10.05}{12.3}\selectfont
\else
  \fontsize{10.2}{12.65}\selectfont
\fi
\setlength{\parskip}{5pt plus .4pt minus .4pt}
\section*{Appendix}
We first show when processing requests together preserves the scores
each would receive in a separate run. We then follow two requests
on the same video to explain why they trigger at different times.
For early alerts, we examine which cues were already present and
what evidence was still missing. For missed events, we check whether
the monitor called the responder in time and whether that call
produced a reply.

\SFsection{Scope of branch isolation}\label{app:equiv}
\begin{SFproposition}\label{prop:isolation}
Fix the tokens and logical positions of branch $b$ and the
post-eviction cache $P_t$ at each layer. Under the mask in
\Eq{eq:mask}, evaluating $b$ alone or alongside other branches in
any order yields the same hidden states and option probabilities
for $b$ in exact arithmetic.
\end{SFproposition}

\noindent\textit{Proof.}\enspace
Branch $b$ starts with the same embeddings in both passes. If its
states agree at a layer's input, tokenwise normalization and
projection at identical rotary positions give identical queries,
keys and values. Each query sees the same cached tokens and causal
prefix, so the softmax weights and weighted sum agree. Residual
connections and tokenwise feed-forward updates preserve equality.
Induction over layers gives the same states and readout in
\Eq{eq:readout}.\hfill$\square$

For $|\Delta_t|$ new observation tokens and $L=\sum_b L_b$ suffix
tokens across $B$ branches, each layer saves
\[
  \underbrace{B|\Delta_t|+L}_{\text{Separate passes}}
  \quad-\quad
  \underbrace{(|\Delta_t|+L)}_{\text{Shared pass}}
  \quad=\quad
  \underbrace{(B-1)|\Delta_t|}_{\text{Token projections saved}} .
\]
Both layouts retain $L|P_t|+\sum_b L_b(L_b+1)/2$ visible attention
pairs per head for the suffixes. The cache holds at most
$C_{\rm sys}+C_v+C_a+C_w$ slots. Temporary storage depends on the active branches.

\SFsection{Implementation details}\label{app:training}
The proof fixes the cache and the request. In the experiments,
which observations enter that cache depends on the available
modalities, and the same score can lead to different actions
under different request policies.

\subsection{Training data and model selection}\label{app:data}
We draw on FineVideo \citep{finevideo}, CG-Bench \citep{cgbench},
ViSpeak-Instruct \citep{vispeak}, Perception Test \citep{perceptiontest},
COIN \citep{coin}, TimeLens2 \citep{timelens} and streaming question
answering archives. For the Omni monitor (\Fig{fig:training}), we
also draw on AudioSet \citep{audioset}, VGGSound \citep{vggsound} and
\href{https://huggingface.co/datasets/harryhsing/AVQA-R1-6K}{AVQA-R1-6K}
from EchoInk-R1 \citep{echoink}.
To keep related clips together, we split by
source ID (85\% training, 5\% each for development, calibration
and holdout). Donor clips stay in the same split. Overlap screening
set aside 20,831 records.

For the visual 4B monitor, Stage~I draws 46,959 Trigger, 21,452 L2,
36,023 WriteGate and 11,807 other decisions from 20,125 sources.
Stage~II groups observations into episodes from 12,837 sources.
Of 18,235 positives, 1,297 have disjoint windows. Of 9,882 negatives,
5,944 use swapped conditions.

The visual subset contains 116,241 decisions and 28,117 episodes.
Of these, 51,151 decisions and 13,841 episodes originally included
audio. We retain only requests answerable from frames and strip the
audio before training.

For Omni, each instruction is paired with frames, 16\,kHz audio
or both. Of 26,882 positive episodes, 1,312 have disjoint response
windows. Of 14,640 negatives, 9,993 pair a stream with a condition
from another source in the same task family. During Stage~I we
randomly remove one modality from 15\% of eligible paired Trigger,
L2, WriteGate and audio-visual choice examples.

We train rank-64 LoRA adapters \citep{lora} on the text attention
projections with AdamW, a global batch of 128 and 16 NVIDIA H20
GPUs. The media encoders, output head and responder remain frozen.
We select the Stage~I checkpoint by its composite score on local
decisions, then select the Stage~II checkpoint by sequential
detection performance (\Tab{tab:hyperparameters}).

\clearpage
\fontsize{10.2}{12.7}\selectfont
\setlength{\parskip}{6.2pt plus .4pt minus .4pt}
\subsection{Training objectives}\label{app:loss}
In Stage~I we align the original and reordered predictions $p,p'$
by option meaning. The average of their class-weighted cross-entropies
trains the label prediction. We add a symmetric KL term for agreement
and three terms for calibration,
\[
  \mathcal L_{\rm I}=\overline{\mathrm{CE}}_{\boldsymbol c}
    +\lambda_{\rm rd}D_{\rm SKL}(p,p')
    +\lambda_{\rm br}\lVert p-y^*\rVert_2^2
    +\lambda_{\rm soft}D_{\rm KL}(y^*\Vert p)
    +\lambda_{\rm cora}\mathcal L_{\rm CORA}.
\]
Class weights apply to Trigger and WriteGate. The Brier target
$y^*$ is a supplied distribution, a softmax over write rewards at
temperature $\tau_{\rm rew}$ or a one-hot label. We omit the
soft-target KL term for one-hot labels.

For confidence $c$ and a correctness indicator $a$, the calibration term
$\mathcal L_{\rm CORA}=(c-\bar a)^2+\xi(c-a)^2$ compares confidence
with both local accuracy $\bar a$ and individual correctness.
We average outcomes within $\epsilon_{\rm c}$ of $c$ over the last
$H_{\rm c}$ examples, including the current one, and substitute
$a$ if fewer than $n_{\rm c}$ qualify.

In Stage~II, the smooth floor in \Eq{eq:stopping} is
$\operatorname{softplus}_{\beta}(x)=\log(1+e^{\beta x})/\beta$.
The slopes $\beta$ and $\gamma$ are fixed. Each sequence contains
$T$ observations with phase labels $y_t$ and valid first-alert
times $A$.
For a positive episode, we sum the first-hit probabilities over
all valid times to obtain $\mathcal P(A)=\sum_{t\in A}H_t$.
The invalid times $N=\{t<\max A:t\notin A\}$ include both the
period before the first window and the gaps between windows.
For $t\in A$, let $d_t=(t-\min A)/\max(1,\max A-\min A)$ measure
delay from the first opportunity. For a negative episode, $N$
contains every time step and
$\mathcal P(\varnothing)=\prod_{t=1}^T(1-h_t)$.
We combine the first-hitting-time (FHT) loss and per-step
cross-entropy on the Trigger logits $z_t$,
\begin{equation}
  \begin{aligned}
  \mathcal L_{\rm FHT}
  &= \frac{-\log\mathcal P(A)
       +\lambda_{\rm pfa}\mathbf{1}_{A\ne\varnothing}\sum_{t\in N}H_t
       +\lambda_{\rm add}\sum_{t\in A} d_t H_t}{T}\\
  &\quad+\lambda_{\rm drift}
       \underset{t\in N}{\operatorname{mean}}\,
       \operatorname{softplus}_{\beta_{\rm d}}(\ell_t-\delta_{\rm tr}+\mu_{\rm d}),\\
  \mathcal L_{\rm episode}
  &=\lambda_{\rm fht}\mathcal L_{\rm FHT}
       +\frac{\lambda_{\rm ce}}{T}\sum_{t=1}^T\mathrm{CE}(z_t,y_t).
  \end{aligned}
  \label{eq:fht}
\end{equation}
The delay term favors earlier valid alerts, while the drift term
discourages evidence from accumulating at invalid times. It vanishes
when $N$ is empty. This loss does not require sampling
replies and leaves their content and subsequent alerts unscored.

To retain local decisions, 40\% of draws replay Stage~I examples with
unweighted cross-entropy, RD-SKL and hard-label Brier loss. An anchor
penalizes the sum of per-tensor mean squared changes from the Stage~I
adapter. The source file \texttt{settings.tsv} lists the loss coefficients.
The training objective makes an early first alert costly even if
the model later recognizes the event correctly. At inference, the
controller must decide whether a proposed alert is ready to send.

\subsection{Request policies}\label{app:policy}
At inference we apply \Eq{eq:cusum} separately to each pending
request. A crossing proposes a reply. On OmniMMI-PA, L2 can confirm it immediately or on a
second supporting observation within 2\,s (\App{app:traces}).
On ViSpeak, the visual 4B monitor uses an L2 threshold of 0.70 for
identification and incident prompts and 0.50 otherwise. For incidents,
a responder probe can also admit a reply when the reply probability
exceeds both silence and standby.

For a single OVO-Timing clue, we set $m_0=\ell_1$ and use
\mbox{$m_t=m_{t-1}+0.125\min(\ell_t-m_{t-1},0.25)$}.
Evidence accumulates during warm-up, but a reply requires a
subsequent positive increment.

An action can remain visible after a reply. To count it only once,
the controller looks for a fresh rise in onset probability above
0.25 from a moving reference or local trough. Crossing above the
precursor probability also qualifies. A probe scores silence,
standby and reply as $(s,b,r)$. A reply requires $r\geq s+b$ or,
on a pulse, $r\geq(s+b)/1.5$ (\App{app:traces}). A fresh rise or
$r\leq0.25$ rearms the watch subject to cooldown.

\clearpage
\setlength{\parskip}{5pt plus .4pt minus .4pt}
\fontsize{9.8}{11.7}\selectfont
\subsection{Evaluation protocol}\label{app:eval}
We replay 2,599 proactive requests on the benchmark schedules.
PVQA runs at 2\,Hz with S1 on alternate updates and subtitle arrivals.
Other proactive tasks use 1\,Hz decisions, with four frames per
OVO-Timing update. In the visual 4B comparison, both systems
use the SDK clock. Presentation times exceed decision times on
33,379 of 35,379 PVQA TV frames and 31 of 29,955 OmniMMI-PA frames.
We examine this discrepancy in \App{app:delivery}.

For questions at fixed times, the baseline's frame budget determines
what the monitor can change. Our two local baselines without a monitor in
\Tab{tab:main}A read up to 16 recent frames without captions on
OVO-Bench and StreamingBench and all benchmark-sampled frames on
OVBench and ODV-Bench.

Following \citet{onestreamer}, we average over three task groups
on OVO-Bench, 16 subtasks on OVBench and individual questions on
StreamingBench and ODV-Bench. This distinction affects comparisons.
On OVBench, Qwen3-VL-8B gained \SFPairOVGain{} points on the subtask
mean despite \SFPairOVLoss{} fewer correct answers. On StreamingBench,
the visual 4B system answered \SFStreamBHits{} of 2,500 questions
correctly, counting five from an unreadable video as errors. The
published score covers 2,498 questions.

For proactive requests, scoring also depends on which replies count.
OmniMMI-PA scores the first reply even though \Tab{tab:calls} counts
the full schedule. OVO-Timing averages $F_1$ over clues, counts and
steps. PVQA averages four split scores at $\omega=0.5$ and ViSpeak
averages six cues. For these two tasks the judge runs at temperature
zero with thinking disabled and limits of 32 and 256 tokens, respectively.

\input{sections/hyperparameters}
\input{sections/responder-delivery}
\endgroup

\clearpage
\input{evidence/replay}
\input{sections/replay}

\input{sections/audio-timing}
\input{sections/response-audit}
\input{sections/decision-chains}

%% file: sections/appendix-style.tex
\ifdefined\SFfolio
  \fancyhead[LO,RE]{}
  \renewcommand{\headrulewidth}{0pt}
\fi

\newtheorem{SFproposition}{Proposition}[section]
\BeforeBeginEnvironment{SFproposition}{\begingroup
  \setlength{\topsep}{2pt}\setlength{\partopsep}{0pt}}
\AfterEndEnvironment{SFproposition}{\endgroup}

\newcommand{\SFvisual}[3]{%
  \par\addvspace{5pt}\noindent
  \begin{minipage}{\linewidth}\centering\setlength{\parskip}{0pt}%
    \begingroup\fontfamily{qpl}\selectfont
    \input{figures/replay-style.tex}    \resizebox{\linewidth}{!}{\ignorespaces\input{figures/#1.tex}\unskip}%
    \endgroup\par
    \captionof{figure}{#3}\label{#2}%
  \end{minipage}\par\addvspace{5pt}}

\makeatletter
\newcommand{\SFtocStart}{\let\contentsline\SF@appentry}
\newcommand{\SF@appentry}[4]{%
  \ifcsname SF@entry@#1\endcsname
    \csname SF@entry@#1\endcsname{#2}{#3}{#4}%
  \fi}
\newcommand{\SF@entry@section}[3]{%
  \vskip .008\textheight
  \begingroup\sffamily\bfseries\fontsize{10.6}{12.5}\selectfont
    \SF@tocrow{0pt}{1.85em}{#1}{#2}{#3}%
  \endgroup}
\newcommand{\SF@entry@subsection}[3]{%
  \begingroup\normalfont\fontsize{10}{12}\selectfont
    \SF@tocrow{2em}{2.7em}{#1}{#2}{#3}%
  \endgroup}
\newcommand{\SF@tocrow}[5]{%
  \def\numberline##1{\makebox[#2][l]{##1}}%
  \vskip1.4pt
  \hbox{\hyperlink{#5}{\hbox to\linewidth{%
    \vrule width0pt height\dimexpr.0165\textheight-1.4pt\relax
                    depth\dimexpr.0082\textheight-1.4pt\relax
    \hskip#1\relax #3\hskip.65em
    {\color{black!38}\normalfont\fontsize{9}{10}\selectfont
      \leaders\hbox to .57em{\hss.\hss}\hfill}%
    \hskip.4em\makebox[1.6em][r]{#4}}}}%
  \vskip1.4pt}
\newcommand{\SFappendixcontents}{%
  \pdfbookmark[0]{Appendix Contents}{sfcontents}%
  \phantomsection
  \begingroup\def\@currentlabel{}\def\@currentlabelname{Appendix Contents}%
    \label{app:contents}\endgroup
  \section*{Appendix Contents}%
  \begingroup
    \hypersetup{linkcolor=black}%
    \parskip=0pt\parindent=0pt\offinterlineskip
    \def\contentsline##1##2##3##4{}%
    \addtocontents{toc}{\protect\SFtocStart}%
    \@starttoc{toc}%
  \endgroup
  \clearpage}
\makeatother

%% file: figures/replay-style.tex
\colorlet{navy}{SFHeading}
\colorlet{ink}{SFBody}
\colorlet{grey}{SFSecondary}
\colorlet{rulegrey}{SFFineRule!80}
\colorlet{blue}{SFWatch}
\colorlet{green}{SFChoice}
\colorlet{plum}{SFScore}
\colorlet{amber}{SFVerify}
\colorlet{deepgreen}{green!80!black}
\colorlet{deepamber}{amber!80!black}
\colorlet{deepblue}{blue!86!black}
\colorlet{deepplum}{plum!85!black}
\def\regular{\fontsize{11bp}{13.0bp}\selectfont}
\def\smalltx{\fontsize{10.2bp}{11.6bp}\selectfont}
\def\foot{\fontsize{9.55bp}{11bp}\selectfont}
\def\lbl{\fontsize{11.5bp}{13bp}\selectfont\bfseries}

\newcommand{\openGraph}[2]{%
\begin{tikzpicture}[x=1bp,y=-1bp,every node/.style={font=\regular,text=ink,inner sep=0,outer sep=0},line cap=round,line join=round,
edge/.style={-{Stealth[length=4.2bp,width=4bp]},line width=.88bp,draw=##1},
hair/.style={line width=.5bp,draw=rulegrey}, dot/.style={circle,minimum size=4bp,fill=##1}]
\path[use as bounding box](0,0) rectangle (#1,#2);
\begin{scope}[overlay]}
\newcommand{\closeGraph}{\end{scope}\end{tikzpicture}}
\newcommand{\frameat}[4]{%
 \node[anchor=north west] at (#1,#2){\includegraphics[width=#3bp]{assets/print/u#4.jpg}};
 \draw[draw=rulegrey,line width=.44bp] (#1,#2) rectangle ++(#3,{#3*.7333333});
}
\newcommand{\tagat}[6]{%
\fill[rounded corners=1.35bp,#5!14] ({#1-#3/2},{#2-#4/2}) rectangle ++(#3,#4);
\node[font=\smalltx\bfseries,text=#5!78!black] at (#1,{#2-.3}){\strut #6};}
\def\tc#1{\textquotedblleft{}#1\textquotedblright{}}
\newcommand{\ruleone}{Alert me when an egg is being fried in the pan.}
\newcommand{\ruletwo}{Alert me when the fried egg is being served on toast on a plate.}
\newcommand{\ringat}[2]{%
\begin{scope}[shift={(#1,#2)}]
\foreach \i in {0,...,31}{
 \ifnum\i<6\def\cc{navy!84}\else
 \ifnum\i<16\pgfmathtruncatemacro{\pc}{92-7.7*(\i-6)}\edef\cc{blue!\pc}\else
 \ifnum\i<24\pgfmathtruncatemacro{\pc}{90-9.7*(\i-16)}\edef\cc{plum!\pc}\else
 \def\cc{amber!74}\fi\fi\fi
 \begin{scope}[rotate={-90+11.25*(\i+.5)}]
 \fill[\cc,rounded corners=.78bp] (-2.84,-40.5) rectangle (2.84,-31);
 \end{scope}
}
\node[font=\lbl,text=navy] at (0,-6){Ring KV};
\node[font=\foot,text=grey] at (0,7.2){2,912 slots};
\end{scope}}

%% file: sections/hyperparameters.tex
\subsection{Training and inference settings}\label{app:settings}
Both stages update the same LoRA adapter (scale 128, dropout 0.05).
In \Tab{tab:hyperparameters} the first block gives the training
schedule. Stage~II initializes $\delta_{\rm tr}=0.25$ and
$\theta_{\rm tr}=1.5$. For \Fig{fig:timing-ablation}, we fix the drift and calibrate the
threshold on negatives. 

\begin{SFtable}
\setlength{\tabcolsep}{5pt}
\fontsize{9.55}{11.8}\selectfont
\ifdefined\StreamVersion
  \renewcommand{\arraystretch}{1.10}
\else
  \renewcommand{\arraystretch}{1.20}
\fi
\newcommand{\SetGroup}[3]{\Head{#1}&\Head{#2}&\Head{#3}\\\midrule}
\begin{tabularx}{\linewidth}{Y *{2}{>{\centering\arraybackslash}X}}
\toprule
\SFRowFill{SFRowNeutral}
\SetGroup{Training}{Stage I}{Stage II}
Peak learning rate & $1.2\times10^{-4}$ & $2\times10^{-5}$ \\
Warm-up before cosine decay & 5\% of steps & 8\% of steps \\
Visual token dropout after frame 1 & 25\% & 15\% during replay \\
Checkpoint selection set & 1,600 decisions & 400 episodes \\
\ThinRule
\SFRowFill{SFRowMain}
\SetGroup{Streaming context}{Input}{Budget}
Video cache & 336\,px long edge & 256 tokens \\
Audio cache (Omni) & 16\,kHz & 768 tokens \\
History captioning & 128 frames at 4\,fps & 128 output tokens \\
History recall & 12,000 tokens and 16 frames & 16 output tokens \\
Real-time perception & Up to 96 frames & Up to 32 retained \\
OneStreamer-4B & 32 turns (16 for OVO-Timing) & 127 tokens after the prefix \\
\ThinRule
\SFRowFill{SFRowOther}
\SetGroup{4B alert policy}{Trigger}{Additional condition}
PVQA & $\delta=0,\ \theta=0.50$ & 2\,s cooldown \\
OmniMMI-PA & $\delta=0.20,\ \theta=1.50$ & L2 $\geq 0.88$ once or $\geq 0.75$ twice \\
ViSpeak & $\delta=0.20,\ \theta=1.00$ & L2 or incident probe (\App{app:policy}) \\
OVO-Timing (CRR) & $\delta=0.50,\ \theta=\log 8$ & 4 observations for warm-up \\
OVO-Timing (REC) & Rise of 0.05 & 2\,s cooldown \\
OVO-Timing (SSR) & Rise of 0.125 & 4\,s cooldown \\
\bottomrule
\end{tabularx}
\captionof{table}{Training schedules, context budgets and task-specific alert settings.}
\label{tab:hyperparameters}
\end{SFtable}

A reply also changes what the responder sees next. Counts and
procedural steps retain earlier replies. Clean-Observer omits
them for open questions. Where enabled, a standby
marker records $G_t>0$, $p_{\rm pre}+p_{\rm on}\geq0.45$ or a probe
favoring standby over silence. In the first 2\,s of PVQA, a probe can
also admit a reply if $r>\max(s,b)$ and the cooldown has expired.

%% file: sections/responder-delivery.tex
\clearpage
\subsection{From a monitor decision to a delivered reply}\label{app:delivery}
A request can go unanswered even if the monitor calls the responder
on time. We first check what the monitor could see at each decision,
then trace which calls produced replies.

\subsubsection*{When was the evidence available?}
Sampling every second frame of a 3\,fps video at a nominal 2\,Hz
advances the video by two thirds of a second per half-second update.
On PVQA's TV split, affected frames led the SDK clock by a median
of 6.67\,s. Restricting both systems to frames already presented
changed PAUC from 43.49 to 45.06 for OneStreamer-4B and from 56.80 to
58.08 for StreamFork with the visual 4B monitor. On OmniMMI-PA,
neither saw a future frame through its first reply.

For the Omni monitor's V and AV runs on PVQA in \Tab{tab:main}B and the Omni
responder on all proactive tasks in C, we take the latest presented
frame, cut audio before resampling and admit subtitles as they arrive.
PVQA and ViSpeak run to the end of the media unless the policy stops
earlier. Removing the SDK end bound on OVO-Timing left all sampled
frames unchanged. Delaying ViSpeak's preloaded dialogue until its
final timestamp changed three inputs but neither interface's score.

Both audio conditions use OneStreamer-4B with a 32-turn history limit
and the same TV subtitles. We share one run for the 336 requests without audio
and replay the rest separately. We resample the same 1,072 PVQA sources across conditions,
keeping all windows from each source together (3,510 in total).

\subsubsection*{What happens after a call?}
We replayed the same AV monitor proposals with a frozen Qwen3-Omni-30B-A3B
Thinker receiving video and text. One interface forces a reply prefix
and supplies a control history. The native chat interface changes the
history format and lets the model explicitly wait. Both stop at the
first end token or 128 new tokens. Empty and truncated turns do not
count as replies. OmniMMI-PA and ViSpeak stop at the first valid reply.

\begin{SFtable}
\renewcommand{\arraystretch}{1.12}
\begin{tabular*}{\linewidth}{@{\extracolsep{\fill}\hspace{4pt}}lccccccc@{\hspace{4pt}}}
\toprule
\SFRowFill{SFHeaderFill}
\Head{Responder policy} & \multicolumn{4}{c}{\Head{ProactiveVideoQA}} & \multicolumn{3}{c}{\Head{OmniMMI-PA}}\\
\cmidrule(lr){2-5}\cmidrule(l){6-8}
 & PAUC & Covered & Outside & Tokens & Timely (\%) & Early (\%) & Tokens\\
\midrule
Forced prefix & 38.17 & 1,402 & 2,407 & 206,210 & 49.5 & 11.5 & 3,500\\
Native prompt & 51.84 & 3,095 & 19,251 & 1,753,897 & 70.0 & 19.0 & 4,286\\
Native + rate limit & \SFbest{41.62} & 1,668 & 3,649 & 206,113 & \SFbest{58.5} & 14.0 & 3,492\\
\bottomrule
\end{tabular*}
\captionof{table}{The Omni row in \Tab{tab:main}C uses the native prompt without rate limits.
Covered counts windows with a reply. Outside counts replies outside all windows.
Bold marks gains within the output token budget of the forced prefix.}
\label{tab:omni-interface}
\end{SFtable}

On OmniMMI-PA, 45 silent requests and one late reply became timely
with the native prompt, but five timely replies became early. Of 181
requests that reached the responder, 74 yielded text on the first
call with the prefix and 172 with the native interface. Simply removing
the prefix yielded only 33.

The two interfaces tied on OVO-Timing ($F_1$ of 33.13) and ViSpeak
(2.815/5). On PVQA, both made 35,251 calls, yet the native prompt
generated $8.51\times$ as many tokens (\Tab{tab:omni-interface}).

\subsubsection*{How much of the gain survives a cap on generation?}
We limited the native prompt to the total tokens generated by the
forced prefix on each task, including waits, end tokens and truncations.
We set the rate using the full replay workload. On OmniMMI-PA, each
request's first proposal releases a share of the budget. On PVQA,
first proposals release half the budget and all proposals share the
other half. Calls require available credit. For each request,
we wait at least 2\,s between calls on OmniMMI-PA and 4\,s on PVQA.
Input costs and latency can differ.

Relative to the forced prefix, the capped policy gained 3.45 PAUC
points on PVQA and 9.0 percentage points on OmniMMI-PA, retaining
25.2\% and 43.9\% of the original gains. Even with just 6,621 PVQA
calls, it sent more replies outside the scoring windows.

On PVQA, 1,427 windows that received a reply with the unrestricted
native prompt received none under the cap. These windows accounted
for 97.5\% of the 10.22-point PAUC decline. On OmniMMI-PA, all 23
requests that lost a timely alert went unanswered.

%% file: evidence/replay.tex
\expandafter\def\csname SFtracepa89window\endcsname{{34}{50}}
\expandafter\def\csname SFtracepa89held\endcsname{2,3,4,5,10,14,16,17,18,21,24,27,28,29,30,34,35,36,37,38,39}
\expandafter\def\csname SFtracepa89native\endcsname{{2,34}{early}{150}}
\expandafter\def\csname SFtracepa89fork\endcsname{{40}{hit}{1}}
\expandafter\def\csname SFtracepa89\endcsname{pa-89-00/2/observe,pa-89-01/21/observe,pa-89-02/34/observe,pa-89-03/39/observe,pa-89-04/40/observe,pa-89-05/50/observe}
\expandafter\def\csname SFtracepa121window\endcsname{{110}{128}}
\expandafter\def\csname SFtracepa121held\endcsname{16,17,18,19,20,21,22,23,24,25,111,112,113,114,115,116,117}
\expandafter\def\csname SFtracepa121native\endcsname{{22,111,113,116,120,122,126,128}{early}{150}}
\expandafter\def\csname SFtracepa121fork\endcsname{{118}{hit}{1}}
\expandafter\def\csname SFtracepa121\endcsname{pa-121-00/22/observe,pa-121-01/93/observe,pa-121-02/110/observe,pa-121-03/111/observe,pa-121-04/118/observe,pa-121-05/128/observe}
\expandafter\def\csname SFtracepa43window\endcsname{{34}{54}}
\expandafter\def\csname SFtracepa43held\endcsname{6,8,15,19,20,21,22,35,36,37,38,39,41,42,43,45,46,48,49,50,51,52,54,101,105}
\expandafter\def\csname SFtracepa43native\endcsname{{35}{hit}{150}}
\expandafter\def\csname SFtracepa43fork\endcsname{{}{silent}{0}}
\expandafter\def\csname SFtracepa43\endcsname{pa-43-00/10/observe,pa-43-01/34/observe,pa-43-02/35/observe,pa-43-03/44/observe,pa-43-04/51/observe,pa-43-05/54/observe}
\expandafter\def\csname SFtracepa61window\endcsname{{14}{36}}
\expandafter\def\csname SFtracepa61held\endcsname{18,19,20,21,22,23,24,25,26,27,29,31,33,35,36,37}
\expandafter\def\csname SFtracepa61native\endcsname{{17,37,140}{hit}{150}}
\expandafter\def\csname SFtracepa61fork\endcsname{{38}{late}{1}}
\expandafter\def\csname SFtracepa61\endcsname{pa-61-00/10/observe,pa-61-01/14/observe,pa-61-02/17/observe,pa-61-03/36/observe,pa-61-04/37/observe,pa-61-05/38/observe}
\expandafter\def\csname SFtracewrite529count\endcsname{5 calls, 2 captions}
\expandafter\def\csname SFtracewrite529\endcsname{write-529-00/1/full,write-529-01/2/full,write-529-02/3/full,write-529-03/4/caption,write-529-04/5/skip,write-529-05/6/skip,write-529-06/7/skip,write-529-07/8/caption}
\expandafter\def\csname SFtracewrite159count\endcsname{5 calls, 3 captions}
\expandafter\def\csname SFtracewrite159\endcsname{write-159-00/180/caption,write-159-01/181/skip,write-159-02/182/full,write-159-03/183/skip,write-159-04/184/caption,write-159-05/185/skip,write-159-06/186/full,write-159-07/187/caption}
\expandafter\def\csname SFtracewrite521count\endcsname{3 calls, 1 caption}
\expandafter\def\csname SFtracewrite521\endcsname{write-521-00/142/full,write-521-01/143/skip,write-521-02/144/light,write-521-03/145/skip,write-521-04/146/caption,write-521-05/147/skip,write-521-06/148/skip,write-521-07/149/skip}
\expandafter\def\csname SFtracerecall249count\endcsname{35/63}
\expandafter\def\csname SFtracerecall249\endcsname{recall-249-00/19/skip,recall-249-01/20/skip,recall-249-02/21/skip,recall-249-03/42/full,recall-249-04/47/full,recall-249-05/53/full,recall-249-06/58/full,recall-249-07/63/skip}
\expandafter\def\csname SFtracerecall256count\endcsname{36/59}
\expandafter\def\csname SFtracerecall256\endcsname{recall-256-00/8/full,recall-256-01/38/full,recall-256-02/40/full,recall-256-03/42/full,recall-256-04/56/skip,recall-256-05/57/skip,recall-256-06/58/skip,recall-256-07/59/skip}
\expandafter\def\csname SFtracefar1870answer\endcsname{Predicted: Yes \quad Reference: Yes}
\expandafter\def\csname SFtracefar18700\endcsname{far-1870-00/1/peak,far-1870-01/2/skip,far-1870-02/3/peak,far-1870-03/4/skip,far-1870-04/5/peak,far-1870-05/6/skip,far-1870-06/7/peak,far-1870-07/8/skip}
\expandafter\def\csname SFtracefar18701\endcsname{far-1870-08/9/peak,far-1870-09/10/skip,far-1870-10/11/peak,far-1870-11/12/skip,far-1870-12/13/skip,far-1870-13/14/peak,far-1870-14/15/skip,far-1870-15/16/peak}
\expandafter\def\csname SFtracefar18702\endcsname{far-1870-16/18/recent,far-1870-17/19/recent,far-1870-18/20/recent,far-1870-19/21/recent,far-1870-20/22/recent,far-1870-21/23/recent,far-1870-22/24/recent,far-1870-23/25/recent}
\expandafter\def\csname SFtracefar2744answer\endcsname{Predicted: 1 \quad Reference: 2}
\expandafter\def\csname SFtracefar27440\endcsname{far-2744-00/1/peak,far-2744-01/2/skip,far-2744-02/3/peak,far-2744-03/4/skip,far-2744-04/5/peak,far-2744-05/6/skip,far-2744-06/7/peak,far-2744-07/8/skip}
\expandafter\def\csname SFtracefar27441\endcsname{far-2744-08/9/peak,far-2744-09/10/skip,far-2744-10/11/peak,far-2744-11/12/skip,far-2744-12/13/peak,far-2744-13/14/skip,far-2744-14/15/peak,far-2744-15/16/skip}
\expandafter\def\csname SFtracefar27442\endcsname{far-2744-16/18/recent,far-2744-17/19/recent,far-2744-18/20/recent,far-2744-19/21/recent,far-2744-20/22/recent,far-2744-21/23/recent,far-2744-22/24/recent,far-2744-23/25/recent}

%% file: sections/replay.tex
\input{sections/visual-analysis}
\subsection{Which reply counts?}\label{app:alerts}
Did waiting for verification help on these four requests?
OneStreamer-4B can answer several times, but OmniMMI-PA scores
only its first reply. \Fig{fig:alert-trace} compares both policies
on the same clips. Only the scorer sees the target window.

\SFfig[.96\linewidth]{replay-alerts}{fig:alert-trace}{Two gains and two losses with OneStreamer-4B. Only the first
reply counts. Lanes cover each clip. Orange ticks mark proposals
withheld by L2. Calls include silent turns. Requests are shortened.}

Waiting helps when early evidence is incomplete. In PA~089 both
systems describe the same drink. OneStreamer-4B replies at 2\,s,
so its timely reply at 34\,s earns no credit. In PA~121 the early
reply at 22\,s likewise precedes seven timely replies. Across 200
requests, accepting any timely reply would give OneStreamer-4B
146 hits instead of 101.

The cost of waiting appears in PA~043 and PA~061. OneStreamer-4B
answers on time at 35 and 17\,s, respectively. StreamFork stays
silent on the first and replies late on the second. Across all
requests the two policies share 78 hits. StreamFork recovers 32
early and 18 silent cases but loses 23 hits, accounting for the
gain from 101 to 128 in \Sec{sub:main}.
\clearpage
\subsection{Which observations lead to a memory write?}\label{app:writes}
A pending alert tells the monitor what to look for. Before a user
asks a question, it must decide what to remember without that cue.
WriteGate can call the captioner, which may still return silence.
\Fig{fig:hr-trace}a tracks both decisions over eight updates per clip.

\SFfig[.955\linewidth]{replay-memory}{fig:hr-trace}{History recall on OVO-Bench.
Gray marks skipped calls. In (a), Light and Full mark calls that returned silence and \emph{text} marks a caption. In (b), the labels record the gate action
and the counts cover the full prefix.}

In OVO~0529 three calls return silence before the captioner records
the baking spray and, after three skips, the spinach. In OVO~0159,
five calls yield three captions about the microwave, the bowl and
its placement. The timing of a call also matters. In OVO~0521 a Light
call at 144\,s returns silence. A Full call two seconds later records
the pour. The 24 updates yield 13 calls and six captions.

Panel (b) shows intervals with known gate actions in a separate
Qwen3-VL-4B run. Similar views at 53 and 63\,s in OVO~0249 prompt
only one call. In OVO~0256 the last four updates skip captioning,
yet the responder locates the cookbook. Skipped frames remain
available in the recent window, so a correct answer alone cannot
establish that the model used a caption.
\clearpage
\subsection{Which historical frames reach the responder?}\label{app:retrieval}
A skipped caption need not erase the underlying frame. For forward
responding, the question itself guides a search over an independent
frame archive. In \Fig{fig:peak-trace}, both questions arrive at
25\,s. Each gets eight recent frames and eight earlier frames
selected for that question.

\SFfig{replay-retrieval}{fig:peak-trace}{Query-time retrieval with the
Omni (AV) monitor and OneStreamer-4B. Green marks the selected archive frames.
Gray marks the remaining candidates. Blue marks the eight recent frames.}

The archive ends half a second before the recent eight-second
interval begins. This leaves 16 candidates at one-second intervals
through 16\,s. The monitor scores them visually and prefers peaks at
least two seconds apart. The responder reads the video again at the
selected times. Its recent frames span 17.97--24.97\,s, rounded
in the figure.

In OVO~1870 the question is whether the paper has been folded.
The selected frames include the hands manipulating the paper and
later views of the fold. A single completed step suffices, and the
responder correctly answers yes. In OVO~2744 the question asks
how many long jumps occurred. The selected times run from 1 to 15\,s
in two-second steps. Several frames can describe the approach to
one jump. The responder returns one when the reference is two.

The counting error could arise at either stage. The monitor may have
omitted a useful view, or the responder may have grouped several
views into one event. In a separate experiment with the visual
4B monitor, rows B and C of \Tab{tab:ovo-frames} hold frame
counts fixed and vary the retrieval policy. Both give the responder access to
earlier frames. Selecting them by score raises FAR accuracy from
52.06\% to \SFOVOPeakFAR\%.

%% file: sections/visual-analysis.tex
\SFsection{Visual analysis of streaming decisions}\label{app:replay}
\subsection{Why do two requests trigger at different times?}\label{app:shared-rules}

The policies in \App{app:policy} apply separately to each request.
To see why this matters, consider a user who asks for one alert
when an egg starts frying and another when it is served on toast.
Both requests see the egg enter the pan. Only the first is ready
for a reply. We follow both through 195 half-second updates in
a recorded demonstration (\Fig{fig:rules}).

  \par\addvspace{5pt}\noindent
  \begin{minipage}{\linewidth}\centering\setlength{\parskip}{0pt}%
    \begingroup\fontfamily{qpl}\selectfont
    \input{figures/replay-style.tex}    \resizebox{\linewidth}{!}{\ignorespaces\input{figures/replay-fork.tex}\unskip}%
    \endgroup\par
    
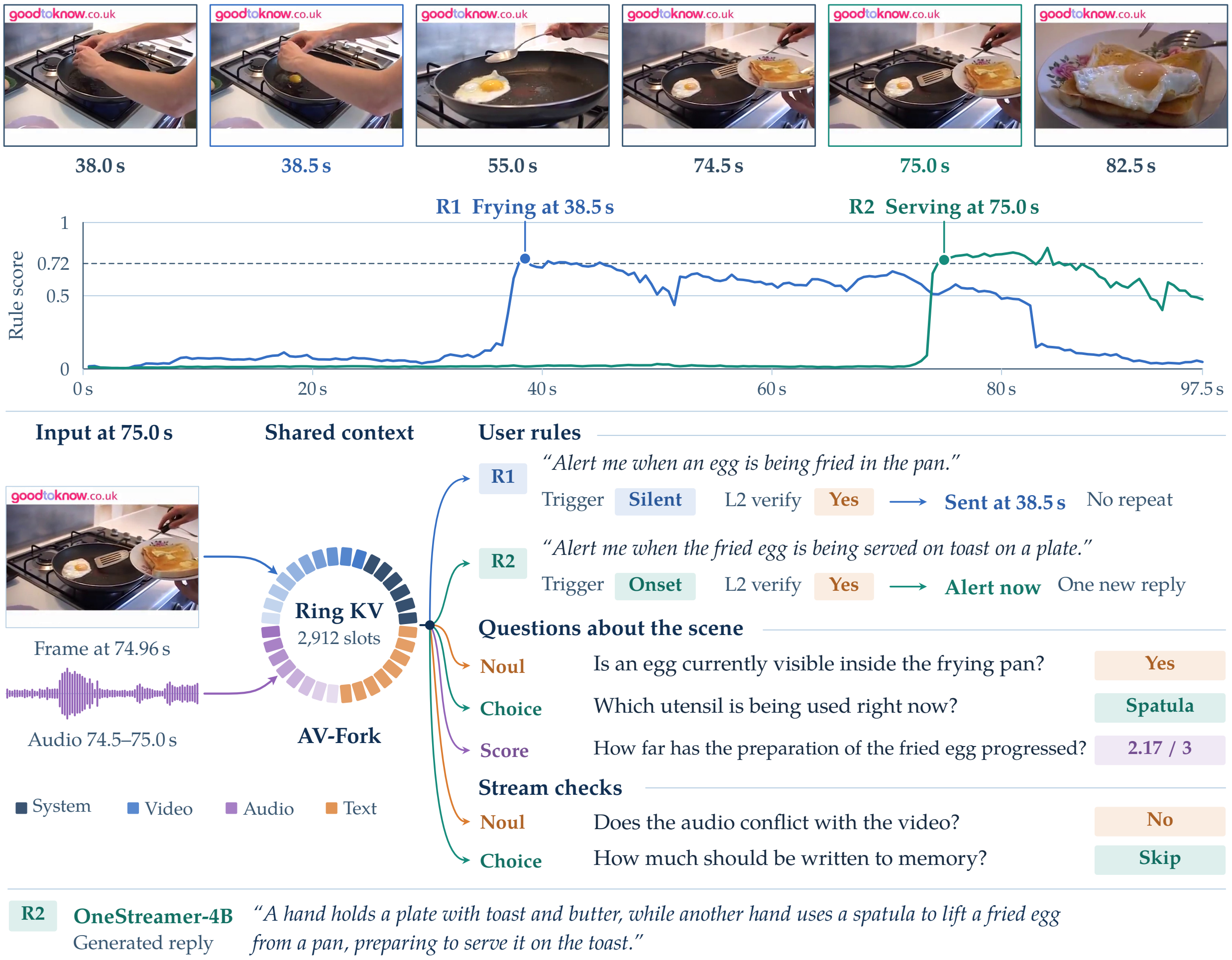
\captionof{figure}{Two requests on the same \href{https://www.youtube.com/watch?v=jGM8EImhpXg}{GoodtoKnow video}.
The six frames show selected updates. The curves cover the entire clip,
and the lower panel expands the second alert at 75.0\,s.}\label{fig:rules}%
  \end{minipage}\par\addvspace{5pt}

For this demonstration, each request fires once after two consecutive
scores of at least 0.72. The score is the onset probability, averaged
with the verification probability when available. This differs from
the accumulator used for the benchmark runs. The frying score rises
from 0.731 at 38.0\,s to 0.754 at 38.5\,s. The serving score is still
0.016 at 38.5\,s. It first passes the threshold at 74.5\,s
and remains above it at 75.0\,s.

At 75.0\,s the monitor evaluates nine branches over 2,912 occupied
cache slots. The video contributes 2,048 slots, the audio 768, the
system instruction 63 and the working text 33.
Each request has a trigger and a verification. Three other branches
describe the scene and two check the soundtrack and memory policy.
Both verifiers return yes, but the frying request has already been
answered. Only the serving request produces a new reply. Skipping
the caption write does not block that reply.

The serving alert illustrates a timing error. At 75.0\,s
the responder describes the cook \emph{preparing} to serve the egg,
which is still in the pan. At 82.5\,s the egg is on the toast.
The progress score rises from 2.17 to 2.86 out of three, where
three denotes a served egg, yet the presence check still places
the egg in the pan. Two branches can use the same evidence and
disagree about what it shows.

\clearpage
\subsection{How often do questions share an update?}\label{app:overlap}

The nine reads in \Fig{fig:rules} serve just two user requests.
To see how often separate requests actually overlap in the benchmarks,
we reconstructed the active intervals of 370 requests on 170 videos
from three benchmarks. We kept the intervals fixed and replayed only
the monitor. In \Fig{fig:profile}, $K$ counts active questions at an
update. We count every question once regardless of its auxiliary checks.

  \par\addvspace{5pt}\noindent
  \begin{minipage}{\linewidth}\centering\setlength{\parskip}{0pt}%
    \begingroup\fontfamily{qpl}\selectfont
\input{figures/replay-style.tex}    \resizebox{\linewidth}{!}{\ignorespaces\input{figures/replay-overlap.tex}\unskip}%
    \endgroup\par
    
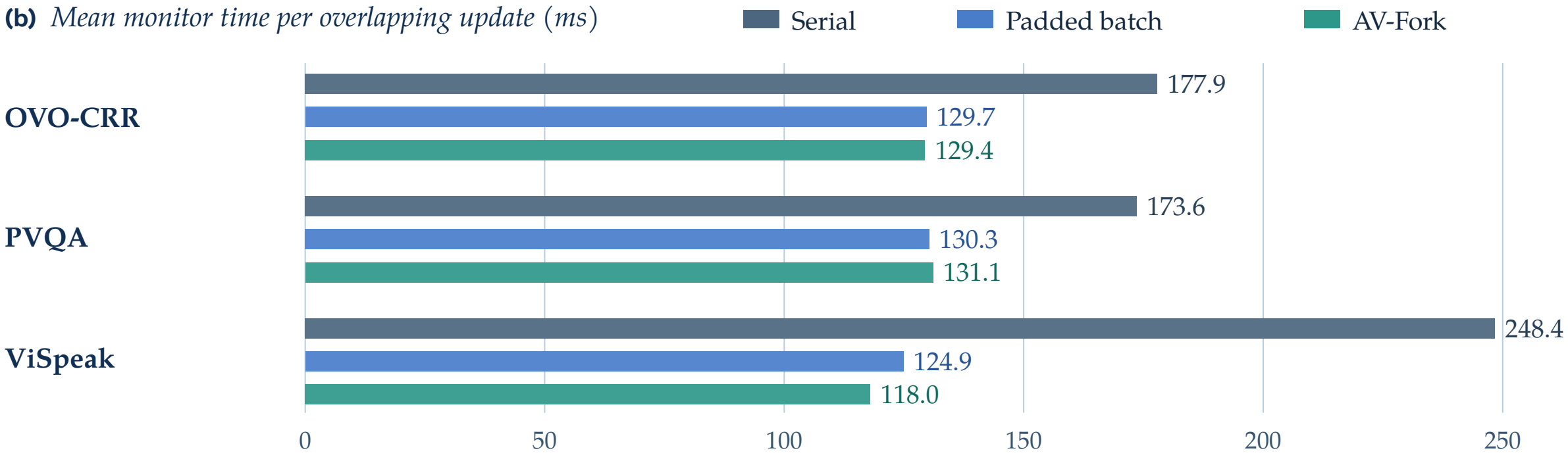
\captionof{figure}{Concurrent updates in three monitor replays.
Each update counts once. All three implementations encode the incoming frames once
and read the same prefix. Timings exclude reply generation.}\label{fig:profile}%
  \end{minipage}\par\addvspace{5pt}

On 64 videos, 139 questions overlapped at least once. Exactly two questions
were active on 2,298 of the 2,409 overlapping updates (95.4\%).
PVQA accounts for 2,103 updates, but both four-question updates
come from OVO-CRR. The sixteen-watch experiment in \Sec{sub:analysis}
measures how cost grows under load. Counting one read per active question gives
4,931 reads on 2,409 shared updates. The difference of 2,522 assumes
fixed request lifetimes. The service replay in \Sec{sub:analysis}
lets requests end as the system answers them, so its savings differ.

To isolate the cost of reading the shared history, we encode each
update once in all three runs. Serial execution reads one question
at a time. Padding batches separate rows and AV-Fork packs isolated
branches. On PVQA the mean falls from 173.6\,ms for serial reads
to 130.3\,ms with padding and 131.1\,ms with AV-Fork. On OVO-CRR
the two batched methods differ by 0.3\,ms. On ViSpeak AV-Fork saves
6.9\,ms over padding, but only 70 updates overlap. With two active
questions on most updates, both methods capture much of the benefit
of processing the reads together.

The equivalence in \App{app:equiv} assumes exact arithmetic.
To check whether reduced precision changes when an alert fires,
we compare each trigger sequence with serial execution.
AV-Fork matches all 17 OVO-CRR and 19 ViSpeak sequences. On PVQA
it matches the first trigger for 97 of 103 questions and the full
sequence for 82. Thus a match on the first trigger
can hide later differences. Agreement includes shared silence on
seven OVO-CRR questions. These comparisons concern trigger times.
We score answers separately, one question at a time (\Tab{tab:main}).

\clearpage
\subsection{What evidence does a user request require?}\label{app:scenario-branches}

Even if two branches read the same frames, the user's wording
determines which frames matter. Seeing a plane wing may answer a
question about the current view. A request to see the wing both
on the ground and in flight requires evidence from two points in
time. In \Fig{fig:scenarios}, each clip has one recorded request.
We add two illustrative questions to show what a verifier or a
choice branch could inspect at that update.

  \par\addvspace{5pt}\noindent
  \begin{minipage}{\linewidth}\centering\setlength{\parskip}{0pt}%
    \begingroup\fontfamily{qpl}\selectfont
\input{figures/replay-style.tex}    \resizebox{\linewidth}{!}{\ignorespaces\input{figures/replay-scenarios.tex}\unskip}%
    \endgroup\par
    
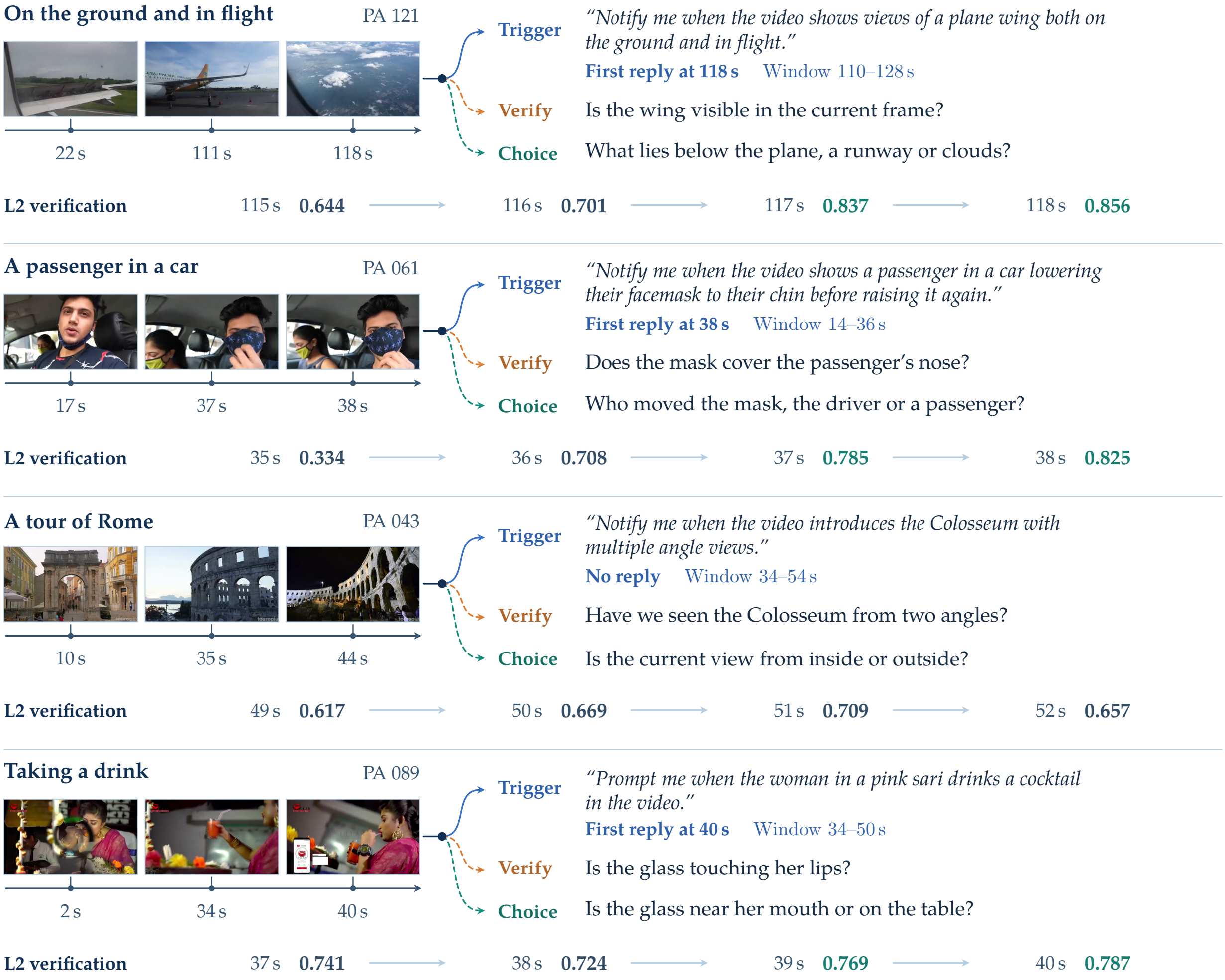
\captionof{figure}{Four OmniMMI-PA requests.
Solid arrows show recorded requests and first replies. Dashed arrows show
illustrative questions with no recorded outputs. Each row gives four
consecutive verification scores for the recorded request. Green marks
scores of at least 0.75.}\label{fig:scenarios}%
  \end{minipage}\par\addvspace{5pt}

In PA~121 the wing is visible on the ground at 22\,s. The view
over the clouds supplies the missing evidence. Verification rises
from 0.701 to 0.837, then 0.856. The first reply at 118\,s falls
inside the window. PA~043 also requires several views, this time
of the Colosseum. Recognizing the building in one frame would
leave the number of viewpoints unresolved. None of 25 proposals
passed verification, so the responder was never called.

The other two requests concern an action. In PA~061 a covered face
could precede or follow the passenger lowering the mask. The order
of the observations matters. Verification reaches 0.708 at
36\,s, the last eligible second. The next two scores clear 0.75.
The first reply describes both movements but arrives two seconds late. In PA~089 the person is already visible at 2\,s. Verification clears
0.75 at 39 and 40\,s while the window is still open.

These four requests pose different risks for a verifier. Confirming
an object can be too permissive for a sequence of actions, while
waiting for a second clear view can exhaust the time available.
We next compare both systems on the same four clips to see which
decisions changed the score.

\clearpage

%% file: figures/replay-fork.tex
\openGraph{648}{496}
\foreach \xx/\img/\labelx/\c in {6/076/38.0/grey,113/077/38.5/blue,220/110/55.0/grey,327/149/74.5/grey,434/150/75.0/green,541/165/82.5/grey}{
  \frameat{\xx}{2}{100}{\img}
  \draw[draw=\c, line width=.72bp] (\xx,2) rectangle ++(100,73.33);
  \node[font=\regular\bfseries,text=\c!87!black] at ({\xx+50},85){\labelx\,s};
}
\begin{scope}[shift={(0,32)}]
\draw[hair] (47,83)--(628,83);
\draw[hair] (47,121)--(628,121);
\draw[grey,dash pattern=on 2.5bp off 2bp,line width=.6bp] (47,104.28)--(628,104.28);
\draw[grey,line width=.6bp] (47,83)--(47,159)--(628,159);
\node[font=\smalltx,text=grey,rotate=90] at (12,121){Rule score};
\foreach \y/\z in {83/1,104.28/0.72,121/0.5,159/0}{
\node[anchor=east,font=\foot,text=grey] at (40,\y){\z};}
\input{figures/replay-scores}
\end{scope}
\draw[hair] (7,213)--(641,213);
\begin{scope}[shift={(0,191)}]
\node[font=\lbl,text=navy] at (58,34){\strut Input at 75.0\,s};
\node[font=\lbl,text=navy] at (180,34){\strut Shared context};
\frameat{7}{61}{100}{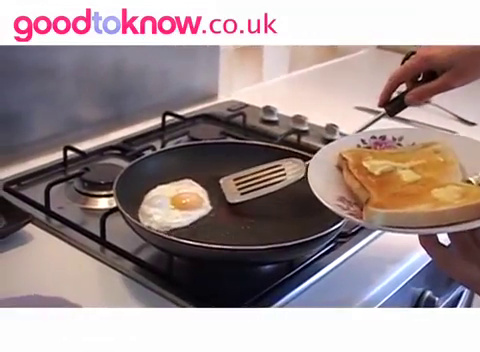}
\node[font=\smalltx,text=grey] at (57,145){Frame at 74.96\,s};
\draw[hair] (7,168.55)--(107,168.55);
\newcommand{\wavebar}[2]{\draw[plum,line width=.97bp] ({7+#1*100},{168.55-13*#2}) -- ({7+#1*100},{168.55+13*#2});}
\input{figures/replay-wave}
\node[font=\smalltx,text=grey] at (57,192){Audio 74.5--75.0\,s};
\ringat{180}{133}
\foreach \sgn/\c in {-1/blue,1/plum}{
  \begin{scope}[shift={(180,133)},yscale=\sgn]
    \draw[draw=\c,line width=1.1bp,-{Stealth[length=5.0bp,width=4.6bp,inset=1.05bp]}]
      (-70,35.55) -- (-60,35.55)
      .. controls (-46,35.55) and (-42.2,34.63) ..
      ({-41.3*cos(39.375)},{41.3*sin(39.375)});
  \end{scope}}
\node[font=\lbl,text=navy] at (180,190){AV-Fork};
\foreach \x/\c/\txt in {12/navy/System,70/blue/Video,121/plum/Audio,173/amber/Text}{
 \fill[rounded corners=.6bp,\c!82] (\x,225)rectangle++(6,6);
 \node[anchor=west,text=grey,font=\foot] at ({\x+9},228){\txt};}
\draw[navy,line width=1.02bp] (222,133)--(227,133);
\foreach \yp/\c/\xone/\yone/\xtwo in {
 57/blue/227/95/229,101/green/237/131/234,
 154/amber/241/132/234,176/green/238/136/232,
 198/plum/235/144/230,235/amber/230/151/232,
 255/green/227/162/227}{
 \draw[edge=\c] (227,133) .. controls (\xone,\yone) and (\xtwo,\yp) .. (248,\yp);
}
\fill[navy] (227,133) circle (2.5);
\node[anchor=west,font=\lbl,text=navy] at (252,34){\strut User rules};
\draw[hair] (314,34.5)--(640,34.5);
\tagat{265}{57}{25}{16}{blue}{R1}
\tagat{265}{101}{25}{16}{green}{R2}
\node[anchor=west,font=\regular\itshape] at (285,50){\tc{\ruleone}};
\node[anchor=west,font=\regular\itshape] at (285,94){\tc{\ruletwo}};
\foreach \y/\c/\trig/\out in {69/blue/Silent/Sent at 38.5\,s,113/green/Onset/Alert now}{
 \node[anchor=west,font=\smalltx,text=grey] at (285,\y){Trigger};
 \tagat{344}{\y}{42}{14.2}{\c}{\trig}
 \node[anchor=west,font=\smalltx,text=grey] at (380,\y){L2 verify};
 \tagat{442}{\y}{31}{14.2}{amber}{Yes}
 \draw[edge=\c] (466,\y)--(485,\y);
 \node[anchor=west,font=\regular\bfseries,text=\c!85!black] at (494,\y){\out};
}
\node[anchor=west,font=\smalltx,text=grey] at (568,69){No repeat};
\node[anchor=west,font=\smalltx,text=grey] at (553,113){One new reply};
\node[anchor=west,font=\lbl,text=navy] at (252,135){Questions about the scene};
\draw[hair] (400,135.5)--(640,135.5);
\newcommand{\probe}[5]{%
 \node[anchor=west,font=\smalltx\bfseries,text=#2!80!black] at (253,#1){#3};
 \node[anchor=west,font=\regular] at (312,#1){#4};
 \tagat{606}{#1}{68}{15.3}{#2}{#5}}
\probe{154}{amber}{Noul}{Is an egg currently visible inside the frying pan?}{Yes}
\probe{176}{green}{Choice}{Which utensil is being used right now?}{Spatula}
\probe{198}{plum}{Score}{\smalltx How far has the preparation of the fried egg progressed?}{2.17 / 3}
\node[anchor=west,font=\lbl,text=navy] at (252,217){Stream checks};
\draw[hair] (339,217.5)--(640,217.5);
\probe{235}{amber}{Noul}{Does the audio conflict with the video?}{No}
\probe{255}{green}{Choice}{How much should be written to memory?}{Skip}
\draw[hair] (8,270)--(640,270);
\tagat{21}{284}{25}{16}{green}{R2}
\node[anchor=west,font=\regular\bfseries,text=deepgreen] at (42,284){OneStreamer-4B};
\node[anchor=west,font=\smalltx,text=grey] at (42,299){Generated reply};
\node[anchor=west,font=\regular\itshape,text=navy] at (135,284){\textquotedblleft{}A hand holds a plate with toast and butter, while another hand uses a spatula to lift a fried egg};
\node[anchor=west,font=\regular\itshape,text=navy] at (135,299){from a pan, preparing to serve it on the toast.\textquotedblright{}};
\end{scope}
\closeGraph

%% file: figures/replay-scores.tex
\draw[hair] (47.00,159)--++(0,3);
\node[font=\foot,text=grey] at (47.00,169){0\,s};
\draw[hair] (166.18,159)--++(0,3);
\node[font=\foot,text=grey] at (166.18,169){20\,s};
\draw[hair] (285.36,159)--++(0,3);
\node[font=\foot,text=grey] at (285.36,169){40\,s};
\draw[hair] (404.54,159)--++(0,3);
\node[font=\foot,text=grey] at (404.54,169){60\,s};
\draw[hair] (523.72,159)--++(0,3);
\node[font=\foot,text=grey] at (523.72,169){80\,s};
\draw[hair] (628.00,159)--++(0,3);
\node[font=\foot,text=grey] at (628.00,169){97.5\,s};
\draw[blue,line width=1.30bp] plot coordinates {(49.9795,157.6266) (52.9590,157.4461) (55.9385,158.2493) (58.9179,158.3857) (61.8974,158.5373) (64.8769,158.4793) (67.8564,158.6224) (70.8359,158.4277) (73.8154,157.4677) (76.7949,157.2219) (79.7744,156.1623) (82.7538,156.2092) (85.7333,156.4000) (88.7128,156.0612) (91.6923,156.2649) (94.6718,154.7245) (97.6513,153.2683) (100.6308,152.9644) (103.6103,153.7699) (106.5897,153.3771) (109.5692,153.4829) (112.5487,153.6287) (115.5282,153.4373) (118.5077,153.4310) (121.4872,153.8361) (124.4667,154.1741) (127.4462,154.0509) (130.4256,154.1465) (133.4051,153.7746) (136.3846,154.3147) (139.3641,153.5977) (142.3436,152.6878) (145.3231,152.1450) (148.3026,151.9576) (151.2821,150.4189) (154.2615,152.4111) (157.2410,152.7010) (160.2205,152.4315) (163.2000,151.7561) (166.1795,153.5913) (169.1590,154.0487) (172.1385,154.0699) (175.1179,154.1284) (178.0974,153.6067) (181.0769,154.0639) (184.0564,154.0842) (187.0359,153.1095) (190.0154,153.5027) (192.9949,153.4929) (195.9744,153.8346) (198.9538,154.3353) (201.9333,154.9081) (204.9128,154.3757) (207.8923,154.8550) (210.8718,154.5708) (213.8513,154.6092) (216.8308,155.2073) (219.8103,155.2505) (222.7897,156.1351) (225.7692,155.5232) (228.7487,155.2676) (231.7282,154.5889) (234.7077,152.3596) (237.6872,151.5254) (240.6667,152.0244) (243.6462,152.5457) (246.6256,151.6746) (249.6051,152.9017) (252.5846,151.6196) (255.5641,149.4363) (258.5436,149.4768) (261.5231,145.7336) (264.5026,146.7174) (267.4821,130.4041) (270.4615,112.0196) (273.4410,103.4812) (276.4205,101.7289) (279.4000,105.0799) (282.3795,106.0661) (285.3590,106.3787) (288.3385,103.0589) (291.3179,104.3909) (294.2974,103.5947) (297.2769,103.6553) (300.2564,104.6346) (303.2359,104.1970) (306.2154,105.5252) (309.1949,105.8485) (312.1744,105.3761) (315.1538,103.7691) (318.1333,105.1911) (321.1128,105.8053) (324.0923,107.5751) (327.0718,108.1599) (330.0513,110.2255) (333.0308,109.0229) (336.0103,113.9783) (338.9897,110.5205) (341.9692,114.9136) (344.9487,120.3913) (347.9282,116.7045) (350.9077,118.7347) (353.8872,125.8650) (356.8667,111.0936) (359.8462,111.5520) (362.8256,109.8682) (365.8051,109.4022) (368.7846,110.9703) (371.7641,111.3517) (374.7436,112.9544) (377.7231,113.3710) (380.7026,112.6422) (383.6821,110.0765) (386.6615,112.5503) (389.6410,112.7663) (392.6205,113.1961) (395.6000,113.9502) (398.5795,113.7680) (401.5590,115.0973) (404.5385,114.7852) (407.5179,116.8325) (410.4974,114.6559) (413.4769,114.2562) (416.4564,115.4776) (419.4359,115.4422) (422.4154,115.6499) (425.3949,112.4135) (428.3744,112.4429) (431.3538,113.1940) (434.3333,114.2641) (437.3128,115.9139) (440.2923,115.7931) (443.2718,118.5459) (446.2513,115.7830) (449.2308,112.6119) (452.2103,111.2543) (455.1897,110.8361) (458.1692,111.1870) (461.1487,110.6254) (464.1282,110.3548) (467.1077,108.3479) (470.0872,109.3595) (473.0667,110.2448) (476.0462,111.8829) (479.0256,113.5018) (482.0051,115.0703) (484.9846,117.8298) (487.9641,120.1078) (490.9436,120.2473) (493.9231,118.7643) (496.9026,117.2916) (499.8821,115.1304) (502.8615,116.9407) (505.8410,117.2863) (508.8205,117.1820) (511.8000,118.8981) (514.7795,118.5256) (517.7590,118.9294) (520.7385,119.8952) (523.7179,122.5889) (526.6974,122.1338) (529.6769,122.6420) (532.6564,122.8513) (535.6359,124.3998) (538.6154,126.0865) (541.5949,147.8022) (544.5744,146.0062) (547.5538,147.4799) (550.5333,147.7324) (553.5128,148.0141) (556.4923,149.3515) (559.4718,149.0708) (562.4513,150.7748) (565.4308,150.9464) (568.4103,151.3504) (571.3897,151.5546) (574.3692,151.9629) (577.3487,151.2424) (580.3282,152.0531) (583.3077,151.3961) (586.2872,153.1736) (589.2667,153.7595) (592.2462,155.0110) (595.2256,154.6415) (598.2051,155.2506) (601.1846,156.0805) (604.1641,155.8935) (607.1436,156.2690) (610.1231,155.8648) (613.1026,156.0171) (616.0821,156.1979) (619.0615,155.4999) (622.0410,155.4615) (625.0205,154.6668) (628.0000,155.3827)};
\draw[green,line width=1.30bp] plot coordinates {(49.9795,158.1110) (52.9590,158.0427) (55.9385,158.2733) (58.9179,158.4112) (61.8974,158.4869) (64.8769,158.5390) (67.8564,158.5247) (70.8359,158.5485) (73.8154,158.3450) (76.7949,158.2641) (79.7744,158.2765) (82.7538,158.2635) (85.7333,158.3342) (88.7128,158.2436) (91.6923,158.3033) (94.6718,158.1021) (97.6513,157.7921) (100.6308,157.9825) (103.6103,157.9809) (106.5897,157.8642) (109.5692,158.0417) (112.5487,157.9570) (115.5282,157.8490) (118.5077,157.9128) (121.4872,158.0171) (124.4667,157.9850) (127.4462,158.0059) (130.4256,157.9958) (133.4051,157.9335) (136.3846,157.9033) (139.3641,157.8285) (142.3436,157.8516) (145.3231,157.8392) (148.3026,157.6501) (151.2821,157.7114) (154.2615,157.8915) (157.2410,157.6992) (160.2205,157.6577) (163.2000,157.6802) (166.1795,157.7932) (169.1590,157.8735) (172.1385,157.8734) (175.1179,157.7222) (178.0974,157.8395) (181.0769,157.7110) (184.0564,157.6257) (187.0359,157.6013) (190.0154,157.6133) (192.9949,157.6474) (195.9744,157.7056) (198.9538,157.8869) (201.9333,157.7790) (204.9128,157.9415) (207.8923,157.9032) (210.8718,157.9403) (213.8513,157.7007) (216.8308,157.9243) (219.8103,157.7926) (222.7897,157.8838) (225.7692,157.9333) (228.7487,157.9234) (231.7282,157.8145) (234.7077,157.8157) (237.6872,157.7032) (240.6667,157.7807) (243.6462,157.6618) (246.6256,157.6868) (249.6051,157.7011) (252.5846,157.6918) (255.5641,157.5671) (258.5436,157.5568) (261.5231,157.7930) (264.5026,157.5238) (267.4821,157.4693) (270.4615,157.2191) (273.4410,157.5526) (276.4205,157.7835) (279.4000,157.6924) (282.3795,157.5074) (285.3590,157.4168) (288.3385,157.1846) (291.3179,157.3593) (294.2974,157.2749) (297.2769,157.3052) (300.2564,157.2630) (303.2359,157.4902) (306.2154,157.6221) (309.1949,157.4289) (312.1744,157.3324) (315.1538,157.3168) (318.1333,157.3123) (321.1128,157.6455) (324.0923,157.3289) (327.0718,157.1523) (330.0513,156.9464) (333.0308,157.0791) (336.0103,157.1067) (338.9897,157.0907) (341.9692,157.0837) (344.9487,156.4416) (347.9282,156.7024) (350.9077,156.6574) (353.8872,157.4166) (356.8667,157.6267) (359.8462,157.4333) (362.8256,157.0942) (365.8051,157.3306) (368.7846,157.3849) (371.7641,157.5352) (374.7436,157.5199) (377.7231,157.2721) (380.7026,157.6629) (383.6821,157.6761) (386.6615,157.7762) (389.6410,157.5469) (392.6205,157.6965) (395.6000,157.5893) (398.5795,157.7092) (401.5590,157.7122) (404.5385,157.6722) (407.5179,157.7244) (410.4974,157.8449) (413.4769,157.9301) (416.4564,157.9000) (419.4359,157.6185) (422.4154,157.8426) (425.3949,157.8291) (428.3744,158.0424) (431.3538,157.9385) (434.3333,157.9553) (437.3128,158.1720) (440.2923,157.9609) (443.2718,157.8606) (446.2513,157.8836) (449.2308,157.6623) (452.2103,157.7135) (455.1897,157.7850) (458.1692,157.6523) (461.1487,157.7306) (464.1282,157.8536) (467.1077,158.0146) (470.0872,157.7064) (473.0667,157.7828) (476.0462,157.3799) (479.0256,156.4625) (482.0051,154.8631) (484.9846,152.0106) (487.9641,109.4196) (490.9436,103.6678) (493.9231,102.4112) (496.9026,101.3592) (499.8821,100.3770) (502.8615,100.0699) (505.8410,99.6462) (508.8205,100.9492) (511.8000,100.4514) (514.7795,99.1796) (517.7590,100.4634) (520.7385,99.6227) (523.7179,99.4614) (526.6974,99.0270) (529.6769,98.5548) (532.6564,99.1533) (535.6359,100.3079) (538.6154,102.4547) (541.5949,104.7366) (544.5744,101.6337) (547.5538,96.1470) (550.5333,104.9410) (553.5128,103.6131) (556.4923,105.2011) (559.4718,104.5288) (562.4513,107.5277) (565.4308,104.5791) (568.4103,106.2420) (571.3897,107.5359) (574.3692,110.9876) (577.3487,112.4197) (580.3282,116.6448) (583.3077,113.9737) (586.2872,115.8683) (589.2667,116.8264) (592.2462,114.3554) (595.2256,112.2302) (598.2051,116.9486) (601.1846,122.4644) (604.1641,123.5879) (607.1436,128.4604) (610.1231,114.0344) (613.1026,115.6012) (616.0821,118.3017) (619.0615,118.3864) (622.0410,121.2998) (625.0205,121.8122) (628.0000,122.9046)};
\draw[blue,line width=.9bp] (276.4205,101.7289) -- (276.4205,82.5);
\draw[white,line width=1bp,fill=blue] (276.4205,101.7289) circle (3.1bp);
\node[font=\regular\bfseries,text=deepblue] at (276.4205,76){R1\ \ Frying at 38.5\,s};
\draw[green,line width=.9bp] (493.9231,102.4112) -- (493.9231,82.5);
\draw[white,line width=1bp,fill=green] (493.9231,102.4112) circle (3.1bp);
\node[font=\regular\bfseries,text=deepgreen] at (493.9231,76){R2\ \ Serving at 75.0\,s};

%% file: figures/replay-wave.tex
\wavebar{0.006494}{0.166627}
\wavebar{0.019481}{0.103225}
\wavebar{0.032468}{0.085268}
\wavebar{0.045455}{0.125916}
\wavebar{0.058442}{0.121346}
\wavebar{0.071429}{0.099225}
\wavebar{0.084416}{0.104902}
\wavebar{0.097403}{0.149810}
\wavebar{0.110390}{0.117970}
\wavebar{0.123377}{0.083578}
\wavebar{0.136364}{0.157521}
\wavebar{0.149351}{0.085396}
\wavebar{0.162338}{0.064395}
\wavebar{0.175325}{0.167910}
\wavebar{0.188312}{0.131593}
\wavebar{0.201299}{0.128128}
\wavebar{0.214286}{0.227561}
\wavebar{0.227273}{0.152023}
\wavebar{0.240260}{0.161470}
\wavebar{0.253247}{0.172899}
\wavebar{0.266234}{0.167677}
\wavebar{0.279221}{0.514140}
\wavebar{0.292208}{0.792328}
\wavebar{0.305195}{0.844282}
\wavebar{0.318182}{1.000000}
\wavebar{0.331169}{0.828930}
\wavebar{0.344156}{0.760606}
\wavebar{0.357143}{0.872494}
\wavebar{0.370130}{0.765096}
\wavebar{0.383117}{0.758268}
\wavebar{0.396104}{0.673405}
\wavebar{0.409091}{0.608866}
\wavebar{0.422078}{0.405033}
\wavebar{0.435065}{0.574713}
\wavebar{0.448052}{0.394654}
\wavebar{0.461039}{0.148799}
\wavebar{0.474026}{0.491295}
\wavebar{0.487013}{0.181708}
\wavebar{0.500000}{0.141882}
\wavebar{0.512987}{0.121342}
\wavebar{0.525974}{0.146798}
\wavebar{0.538961}{0.102596}
\wavebar{0.551948}{0.118481}
\wavebar{0.564935}{0.116810}
\wavebar{0.577922}{0.088178}
\wavebar{0.590909}{0.093833}
\wavebar{0.603896}{0.106367}
\wavebar{0.616883}{0.120565}
\wavebar{0.629870}{0.074261}
\wavebar{0.642857}{0.098362}
\wavebar{0.655844}{0.092849}
\wavebar{0.668831}{0.144535}
\wavebar{0.681818}{0.305674}
\wavebar{0.694805}{0.367836}
\wavebar{0.707792}{0.246750}
\wavebar{0.720779}{0.170051}
\wavebar{0.733766}{0.200190}
\wavebar{0.746753}{0.174259}
\wavebar{0.759740}{0.145092}
\wavebar{0.772727}{0.100723}
\wavebar{0.785714}{0.101099}
\wavebar{0.798701}{0.086747}
\wavebar{0.811688}{0.080422}
\wavebar{0.824675}{0.180135}
\wavebar{0.837662}{0.373499}
\wavebar{0.850649}{0.447964}
\wavebar{0.863636}{0.312137}
\wavebar{0.876623}{0.255048}
\wavebar{0.889610}{0.228174}
\wavebar{0.902597}{0.259434}
\wavebar{0.915584}{0.325029}
\wavebar{0.928571}{0.250406}
\wavebar{0.941558}{0.322979}
\wavebar{0.954545}{0.284559}
\wavebar{0.967532}{0.284460}
\wavebar{0.980519}{0.331390}
\wavebar{0.993506}{0.393251}

%% file: figures/replay-overlap.tex
\openGraph{648}{468}
\node[font=\regular\itshape,anchor=west,text=navy] at (8,9){\textbf{(a)}\ \ Active questions per update};
\draw[hair](166,9)--(640,9);
\newcommand{\drawfork}[3]{%
\begin{scope}[shift={(#1,68)}]
\node[font=\lbl,text=navy] at (0,-34){#3};
\fill[navy!8,rounded corners=1bp](-54,-7)rectangle++(51,14);
\node[font=\smalltx\bfseries,text=navy] at (-28.5,0){Context};
\draw[navy,line width=.9bp](-3,0)--(4,0);
\foreach \q/\col in {1/blue,2/green,3/amber,4/plum}{
 \ifnum\q>#2\else
 \pgfmathsetmacro{\yy}{(\q-(#2+1)*.5)*15}
 \draw[edge=\col] (4,0)..controls (17,0) and (13,\yy)..(27,\yy);
 \tagat{42}{\yy}{23}{12.5}{\col}{$q_{\q}$}
 \fi}
\fill[navy](4,0)circle(2bp);
\end{scope}}
\drawfork{211}{2}{Two questions}
\drawfork{352}{3}{Three questions}
\drawfork{494}{4}{Four questions}

\node[anchor=west,font=\lbl,text=black] at (8,114){Benchmark};
\node[font=\regular\bfseries,text=black] at (211,114){$K=2$};
\node[font=\regular\bfseries,text=black] at (352,114){$K=3$};
\node[font=\regular\bfseries,text=black] at (494,114){$K=4$};
\node[font=\regular\bfseries,text=black] at (605,114){Total};
\draw[hair] (8,125)--(640,125);
\newcommand{\setrow}[7]{%
 \node[anchor=west,font=\regular\bfseries,text=black] at (8,{#1-6}){#2};
 \node[anchor=west,font=\smalltx,text=grey] at (8,{#1+7}){#3};
 \node[font=\regular] at (211,#1){#4};
 \node[font=\regular] at (352,#1){#5};
 \node[font=\regular] at (494,#1){#6};
 \node[font=\lbl,text=black] at (605,#1){#7};
 \draw[hair] (8,{#1+19})--(640,{#1+19});
}
\newcommand{\sumrow}[4]{
 \node[anchor=west,font=\lbl,text=black] at (8,259){All updates};
 \node[font=\lbl,text=black] at (211,259){#1};
 \node[font=\lbl,text=black] at (352,259){#2};
 \node[font=\lbl,text=black] at (494,259){#3};
 \node[font=\lbl,text=black] at (605,259){#4};}

\input{figures/replay-counts}
\draw[navy,line width=.7bp](8,273)--(640,273);
\node[font=\regular\itshape,anchor=west,text=navy] at (8,293){\textbf{(b)}\ \ Mean monitor time per overlapping update (ms)};
\foreach \xx/\clr/\name in {298/grey/Serial,382/blue/Padded batch,518/green/AV-Fork}{
 \fill[\clr!90] (\xx,289) rectangle ++(14,7);
 \node[font=\smalltx,anchor=west,text=ink] at ({\xx+19},293){\name};}
\foreach \n in {0,50,100,150,200,250}{
  \pgfmathsetmacro{\xx}{126+1.88*\n}
  \draw[hair] (\xx,310) -- (\xx,447);
  \node[font=\foot,text=grey] at (\xx,458){\n};}
\newcommand{\rowtime}[5]{%
  \node[font=\regular\bfseries,anchor=west,text=navy] at (8,#1){#2};
  \foreach \y/\clr/\val in {-13/grey/#3,0/blue/#4,13/green/#5}{
     \fill[\clr!83] (126,{#1+\y-4}) rectangle ({126+1.88*\val},{#1+\y+4});
     \node[font=\smalltx,anchor=west,text=\clr!75!black] at ({130+1.88*\val},{#1+\y}){\val};}}
\input{figures/replay-times}
\closeGraph

%% file: figures/replay-counts.tex
\setrow{146}{OVO-CRR}{4 videos, 17 questions}{192}{42}{2}{236}
\setrow{186}{PVQA}{51 videos, 103 questions}{2,043}{60}{0}{2,103}
\setrow{226}{ViSpeak}{9 videos, 19 questions}{63}{7}{0}{70}
\sumrow{2,298}{109}{2}{2,409}

%% file: figures/replay-times.tex
\rowtime{331}{OVO-CRR}{177.9}{129.7}{129.4}
\rowtime{379}{PVQA}{173.6}{130.3}{131.1}
\rowtime{427}{ViSpeak}{248.4}{124.9}{118.0}

%% file: figures/replay-scenarios.tex
\openGraph{672}{542}
\newcommand{\frameevent}[3]{%
  \node[anchor=north west] at (#1,27){\includegraphics[width=72bp]{assets/print/pa-\caseid-#2.jpg}};
  \draw[hair] (#1,27)rectangle++(72,40.5);
  \draw[grey,line width=.65bp] ({#1+36},69)--++(0,6);
  \fill[grey] ({#1+36},75) circle (1.55bp);
  \node[font=\smalltx,text=grey] at ({#1+36},87){#3\,s};}
\newcommand{\readings}[1]{%
  \node[font=\smalltx\bfseries,text=navy,anchor=west] at (8,115){L2 verification};
  \foreach \i/\timev/\val/\col in {#1}{
    \pgfmathsetmacro{\xx}{157+141*\i}
    \node[font=\smalltx,text=grey,anchor=east] at (\xx,115){\timev\,s};
    \node[font=\regular\bfseries,text=\col!90!black,anchor=west] at ({\xx+10},115){\val};
    \ifnum\i<3\draw[edge=rulegrey] ({\xx+48},115)--({\xx+89},115);\fi
  }}
\newcommand{\swatch}[3]{%
 \def\caseid{#1}
 \ifnum#1=121\else\draw[hair] (8,0)--(664,0);\fi
 \node[anchor=west,font=\lbl,text=navy] at (8,13){#2};
 \node[anchor=east,font=\smalltx,text=grey] at (232,13){PA \ifnum#1<100 0\fi#1};
 \draw[edge=grey] (9,75)--(233,75);
 #3
 \draw[navy,line width=.9bp] (234,47)--(244,47);
 \draw[edge=blue] (244,47).. controls (259,47) and (249,22) .. (267,22);
 \draw[edge=amber,dash pattern=on 2.6bp off 2bp] (244,47).. controls (258,47) and (251,65) .. (267,65);
 \draw[edge=green,dash pattern=on 2.6bp off 2bp] (244,47).. controls (253,49) and (247,87) .. (267,87);
 \fill[navy] (244,47)circle(2.35bp);
 \node[anchor=west,font=\smalltx\bfseries,text=deepblue] at (274,22){Trigger};
}
\newcommand{\question}[2]{%
  \node[anchor=west,font=\regular\itshape,align=left,text=ink] at (321,22){#1};
  \node[anchor=west,font=\smalltx\bfseries,text=deepblue] at (321,44){#2};}
\newcommand{\auxq}[4]{
  \node[anchor=west,font=\smalltx\bfseries,text=deepamber] at (274,65){#1};
  \node[anchor=west,font=\regular] at (321,65){#2};
  \node[anchor=west,font=\smalltx\bfseries,text=deepgreen] at (274,87){#3};
  \node[anchor=west,font=\regular] at (321,87){#4};}
\begin{scope}[shift={(0,2)}]
\swatch{121}{On the ground and in flight}{\frameevent{8}{00}{22}\frameevent{84}{03}{111}\frameevent{160}{04}{118}}
\question{\textquotedblleft{}Notify me when the video shows views of a plane wing both on\\the ground and in flight.\textquotedblright{}}{First reply at 118\,s \quad\textnormal{Window 110--128\,s}}
\auxq{Verify}{Is the wing visible in the current frame?}{Choice}{What lies below the plane, a runway or clouds?}
\readings{0/115/0.644/grey,1/116/0.701/grey,2/117/0.837/green,3/118/0.856/green}
\end{scope}
\begin{scope}[shift={(0,138)}]
\swatch{61}{A passenger in a car}{\frameevent{8}{02}{17}\frameevent{84}{04}{37}\frameevent{160}{05}{38}}
\question{\textquotedblleft{}Notify me when the video shows a passenger in a car lowering\\their facemask to their chin before raising it again.\textquotedblright{}}{First reply at 38\,s \quad\textnormal{Window 14--36\,s}}
\auxq{Verify}{Does the mask cover the passenger's nose?}{Choice}{Who moved the mask, the driver or a passenger?}
\readings{0/35/0.334/grey,1/36/0.708/grey,2/37/0.785/green,3/38/0.825/green}
\end{scope}
\begin{scope}[shift={(0,274)}]
\swatch{43}{A tour of Rome}{\frameevent{8}{00}{10}\frameevent{84}{02}{35}\frameevent{160}{03}{44}}
\question{\textquotedblleft{}Notify me when the video introduces the Colosseum with\\multiple angle views.\textquotedblright{}}{No reply \quad\textnormal{Window 34--54\,s}}
\auxq{Verify}{Have we seen the Colosseum from two angles?}{Choice}{Is the current view from inside or outside?}
\readings{0/49/0.617/grey,1/50/0.669/grey,2/51/0.709/grey,3/52/0.657/grey}
\end{scope}

\begin{scope}[shift={(0,410)}]
\swatch{89}{Taking a drink}{\frameevent{8}{00}{2}\frameevent{84}{02}{34}\frameevent{160}{04}{40}}
\question{\textquotedblleft{}Prompt me when the woman in a pink sari drinks a cocktail\\in the video.\textquotedblright{}}{First reply at 40\,s \quad\textnormal{Window 34--50\,s}}
\auxq{Verify}{Is the glass touching her lips?}{Choice}{Is the glass near her mouth or on the table?}
\readings{0/37/0.741/grey,1/38/0.724/grey,2/39/0.769/green,3/40/0.787/green}
\end{scope}
\closeGraph

%% file: sections/audio-timing.tex
\clearpage
\SFsection{Audio cues and the timing of a first reply}\label{app:clock}
\setlength{\parskip}{5.2pt plus .3pt minus .3pt}
\subsection{Controlling for the presence of sound}\label{app:audio}
The four local tasks in \Tab{tab:av-binding} test audio-visual
correspondence (343 examples), compound and routing rules (1,396),
Trigger (295) and WriteGate (1,726). We remove one track at a time
from paired examples. With drift fixed at 0.25, we set each threshold
just above the fourth-largest peak on the same negative episodes.
The thresholds are 0.522 for video, 1.247 for audio and 1.665 for both.

For the replacement test we take the first 200 positive eight-update
FineVideo episodes in release order. Episode $i$ receives the audio
or video of episode $(i+73)\bmod 200$. We keep the request, the
other track and the scoring window fixed. A donor can still carry
cues relevant to the request.

A score change between two runs need not come from sound.
On ODV-Bench, both runs correctly answered the same 70 of 95
questions with a detected track. All 11 additional correct answers
(4,597 to 4,608) came from questions without detected audio. On
the 82 OVO-Timing counting requests with sound, $F_1$ fell from 63.36 to
61.98, even as the overall score rose from 44.44 to 44.72.

\subsection{Does audio help the monitor or the responder?}\label{app:xs-audio}
X-Stream \citep{xstream} tests questions about multiple synchronized
views. We use its merged videos to study when to answer a single
question. We replay the same 1,978 Forward questions across 206
videos with sound enabled independently for the monitor and the
Qwen3-Omni-30B-A3B responder. We score only the first reply.
The results below use our local judge and are separate from the
eight main benchmarks.

The monitor observes the stream at 1\,Hz but updates its evidence
only at permitted times. The released
\href{https://huggingface.co/datasets/spw2000/X-stream/blob/main/eval_relative_merged_phostream_type.jsonl}{templates}
specify six slots. Three begin at question time $q$ and three at
the annotated onset $a$, one second apart in each group. In a second
replay, we allow a decision every second from $q$ to $q+90$ or the
end of the recording, whichever comes first. This schedule can
run without knowing $a$. \Fig{fig:timing-contrast} shows how
one extra check can change the outcome.

  \par\addvspace{5pt}\noindent
  \begin{minipage}{\linewidth}\centering\setlength{\parskip}{0pt}%
    \begingroup\fontfamily{qpl}\selectfont
\input{figures/replay-style.tex}    \resizebox{\linewidth}{!}{\ignorespaces\input{figures/replay-clock.tex}\unskip}%
    \endgroup\par
    
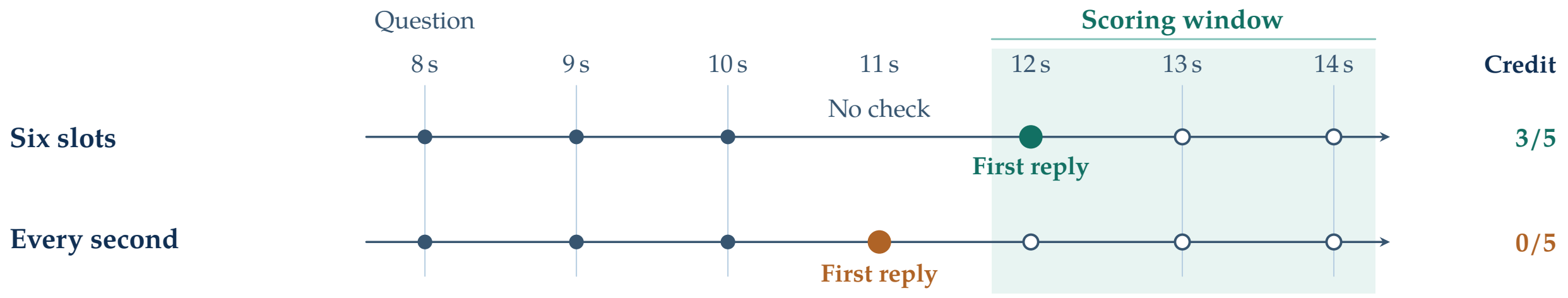
\captionof{figure}{X-Stream All-Day, sample 1,
open question 3. The user asks what the second view shows when a man
points in the first. Shading marks the response window.}\label{fig:timing-contrast}%
  \end{minipage}\par\addvspace{5pt}

In both replays, Omni sees up to 30\,s of the observed video at
2\,fps. Greedy decoding allows 16 tokens for the 1,265 multiple-choice
questions and 96 for the 713 open questions. A gated request gives
Omni one opportunity to reply.

\begin{SFtable}
\renewcommand{\arraystretch}{1.17}
\begin{tabular*}{\linewidth}{@{\extracolsep{\fill}\hspace{4pt}}lcccc@{\hspace{4pt}}}
\toprule
\SFRowFill{SFHeaderFill}
\Head{Decision schedule} & \Head{Neither} & \Head{Monitor only} & \Head{Responder only} & \Head{Both}\\
\midrule
Six slots & 12.70 & 21.25 & 13.80 & 24.91\\
Every second & 5.06 & 4.46 & 5.08 & 5.55\\
\bottomrule
\end{tabular*}
\captionof{table}{Local Forward scores on the 803 questions with sound.
Columns identify which components receive audio. All receive video.}
\label{tab:xs-audio}
\end{SFtable}

Giving sound only to the monitor helped under the six-slot schedule
but lowered the score when it could act every second
(\Tab{tab:xs-audio}). In the latter setting, adding audio to the
responder at the same proposal times raised the score from 4.46 to
5.55. The modest net gain over video alone therefore cannot be
attributed to better timing by the monitor.

For the other 1,175 questions we reuse the same predictions across
audio settings. Over all questions, enabling sound at both stages
raised the score from 17.93 to 22.88 with six slots and from 5.49
to 5.69 at 1\,Hz. The schedule affected the score more than the choice of
audio input. We next examine which replies earned credit.

\clearpage
\subsection{How do the six slots affect the score?}\label{app:forward-reference}
Only a first reply in $[a,a+2]$ seconds earns credit. Our local
Qwen3-235B-A22B judge grades these replies from 0 to 5. We rescale
each grade to 100.
Forward is the fraction of questions answered on time multiplied
by their mean grade. \Tab{tab:local-forward} keeps the responder
and scoring rule fixed while varying when it can answer.

\begin{SFtable}
\renewcommand{\arraystretch}{1.07}
\begin{tabular*}{\linewidth}{@{\extracolsep{\fill}}lccccc@{}}
\toprule
\Head{Policy} & \Head{Early} & \Head{Timely} & \Head{Late or silent}
& \Head{Grade if timely} & \Head{Forward}\\
\midrule
\SFBlockRow{SFRowMain}{6}{(a)}{Six slots tied to the question and annotated onset}
Omni alone & 1,963 & 10 & 5 & 66.00 & 0.33\\
Uniform slot & 969 & 994 & 15 & 77.89 & 39.14\\
StreamFork & 198 & 574 & 1,206 & 78.85 & 22.88\\
\ThinRule
\SFBlockRow{SFRowOther}{6}{(b)}{One decision per second from the question onward}
Omni alone & 1,970 & 3 & 5 & 33.33 & 0.05\\
Random delay & 303 & 69 & 1,606 & 77.10 & 2.69\\
Fixed 5\,s delay & 1,599 & 344 & 35 & 69.01 & 12.00\\
StreamFork & 880 & 155 & 943 & 72.65 & 5.69\\
\quad + 1\,s delay & 765 & 239 & 974 & 77.99 & 9.42\\
\quad + second confirmation & 729 & 232 & 1,017 & 77.93 & 9.14\\
\bottomrule
\end{tabular*}
\captionof{table}{Local Forward scores on 1,978 questions. Each policy uses audio
when available. Conditional grades cover different questions across rows.}
\label{tab:local-forward}
\end{SFtable}

The uniform policy draws one of the six slots and lets Omni answer
from the video observed by that time. Three slots per question fall
in the window by construction. In 14 cases $q+2=a$, so a fourth
listed position also qualifies. This puts 5,948 of 11,868 positions
(\NominalHitRate) inside the window before any video is observed.
The replay merges simultaneous checks and stops at the end of each
clip, leaving 11,837 distinct opportunities.

The draw reached 420 more windows than StreamFork. This difference in
coverage explains the score gap despite similar grades on timely replies.
\[
\text{Uniform slot}\quad \frac{994}{1{,}978}\times77.89\simeq39.14
\qquad\quad
\text{StreamFork}\quad \frac{574}{1{,}978}\times78.85\simeq22.88.
\]
StreamFork avoided 771 early replies but left 1,206 questions
unanswered. The uniform draw illustrates how much timing information
the schedule supplies. A live system cannot construct this list
without knowing the event time.

\subsection{Why can more frequent checks hurt?}\label{app:dense-clock}
Every extra check before the event creates a chance to close the
request too soon. In \Fig{fig:timing-contrast}, a check at 11\,s
preempts a valid reply at 12\,s. Of 574 timely replies with six
slots, 443 became early, 128 stayed timely and three were late or
absent. Just 27 previously silent requests gained a timely reply,
bringing the total to 155.

With drift and threshold fixed at 0.2931 and 1.3068, waiting one
second after a crossing reached 239 windows. Requiring a second
confirmation reached 232. Neither matched a fixed five-second
delay. \Fig{fig:onset-gaps} shows why such a simple policy is
competitive on this set.

  \par\addvspace{5pt}\noindent
  \begin{minipage}{\linewidth}\centering\setlength{\parskip}{0pt}%
    \begingroup\fontfamily{qpl}\selectfont
\input{figures/replay-style.tex}    \resizebox{\linewidth}{!}{\ignorespaces\input{figures/replay-delays.tex}\unskip}%
    \endgroup\par
    
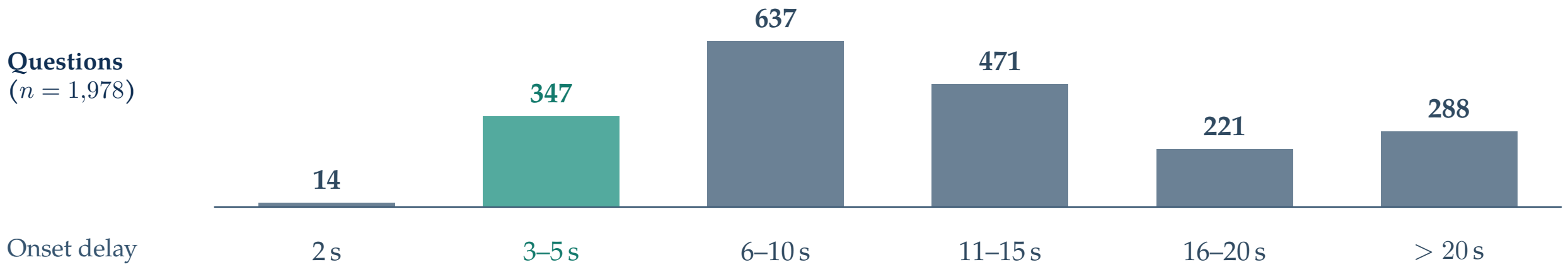
\captionof{figure}{Time from the question to the
annotated onset. A five-second delay can earn credit only for the
347 questions in green.}\label{fig:onset-gaps}%
  \end{minipage}\par\addvspace{5pt}

The fixed delay reached 344 windows despite 1,599 early replies.
StreamFork cut early replies to 880 but answered 483 questions late
and left 460 unanswered. These missed windows outweighed the benefit
of waiting for stronger evidence.

%% file: figures/replay-clock.tex
\openGraph{648}{125}
\fill[green!10] (408,20) rectangle (565,120);
\node[font=\regular\bfseries,text=deepgreen] at (486,9){Scoring window};
\draw[green!55,line width=.72bp] (408,16)--(565,16);
\node[font=\smalltx,text=grey] at (176,9){Question};
\foreach \t in {8,...,14}{
  \pgfmathsetmacro{\xx}{176+62*(\t-8)}
  \ifnum\t=11\relax\else\ifnum\t=12\relax\else\draw[hair] (\xx,35) -- (\xx,113);\fi\fi
  \node[font=\smalltx,text=grey] at (\xx,26){\t\,s};
}
\foreach \y/\name in {56/Six slots,99/Every second}{
  \node[font=\lbl,anchor=west,text=navy] at (6,\y){\name};
  \draw[edge=grey] (152,\y)--(571,\y);
  \foreach \t in {8,9,10}{
     \fill[grey] ({176+62*(\t-8)},\y) circle (3bp);}
  \foreach \t in {13,14}{
     \draw[draw=grey,fill=white,line width=1bp] ({176+62*(\t-8)},\y) circle (3bp);}
}
\draw[draw=grey,fill=white,line width=1bp] (424,99) circle(3bp);
\fill[deepgreen] (424,56) circle(4.8bp);
\fill[deepamber] (362,99) circle(4.8bp);
\node[font=\regular\bfseries,text=deepgreen,anchor=east] at (639,56){3/5};
\node[font=\regular\bfseries,text=deepamber,anchor=east] at (639,99){0/5};
\node[font=\smalltx,text=grey] at (362,44){No check};
\node[font=\smalltx\bfseries,text=deepgreen] at (424,69){First reply};
\node[font=\smalltx\bfseries,text=deepamber] at (362,113){First reply};
\node[font=\smalltx\bfseries,text=navy,anchor=east] at (639,26){Credit};
\closeGraph

%% file: figures/replay-delays.tex
\openGraph{648}{118}
\node[font=\smalltx\bfseries,text=navy,align=left,anchor=west] at (3,34){Questions\\($n=1{,}978$)};
\node[font=\smalltx,text=grey,anchor=west] at (3,105){Onset delay};
\draw[grey,line width=.65bp] (88,87)--(640,87);
\foreach \j/\countx/\txt/\col in {0/\GapTwo/2\,s/grey,1/\GapFive/3--5\,s/green,2/\GapTen/6--10\,s/grey,3/\GapFifteen/11--15\,s/grey,4/\GapTwenty/16--20\,s/grey,5/\GapMore/$>20$\,s/grey}{
 \pgfmathsetmacro{\xx}{134+92*\j}
 \fill[\col!74] ({\xx-28},86.65) rectangle ({\xx+28},{86.65-0.106*\countx});
 \node[font=\lbl,text=\col!87!black] at (\xx,{77-0.106*\countx}){\countx};
 \node[font=\regular,text=\col!87!black] at (\xx,105){\txt};
}
\closeGraph

%% file: sections/response-audit.tex
\clearpage
\SFsection{Why repeated events go unreported}\label{app:failures}
\setlength{\parskip}{5pt plus .5pt minus .4pt}
\subsection{Missed events and empty replies}\label{app:prefix}
On X-Stream a single early reply ends the request. For repeated
events the monitor must keep watching after each reply. With
Qwen3-VL-8B-Instruct, StreamFork raised timely first alerts on
OmniMMI-PA from 90 to 148. On OVO-Timing, however, both systems
score 30.0 after rounding (\Tab{tab:main}). The average hides a
gain in step $F_1$ (15.92 to 28.65) and a drop in count $F_1$ (50.25 to 36.32).
We matched events first to calls and then to replies at those times
(\Tab{tab:ovo-loss}).

\begin{SFtable}
\renewcommand{\arraystretch}{1.23}
\begin{tabular*}{\linewidth}{@{\extracolsep{\fill}\hspace{4pt}}lcccccc@{\hspace{4pt}}}
\toprule
& \multicolumn{4}{c}{\Head{OVO-Timing $F_1$ at 2 s}} &
\multicolumn{2}{c@{}}{\Head{Count events}}\\
\cmidrule(lr){2-5}\cmidrule(l){6-7}
\SFRowFill{SFHeaderFill}
\Head{Policy} & \Head{Clue} & \Head{Count} & \Head{Step} & \Head{Mean}
& \Head{Matched} & \Head{Emitted}\\
\midrule
\SFAuditOvoRows
\bottomrule
\end{tabular*}
\captionof{table}{OVO-Timing, 172 requests. The last two rows use
the same call times. Counting every call as a reply can add false
positives. The final columns count events. $F_1$ uses mean per-clip
precision and recall.}
\label{tab:ovo-loss}
\end{SFtable}

Of 329 count events, 161 matched a Qwen3-VL-8B-Instruct reply.
The other 168 fell into three groups. In 100 windows the monitor
never called. In 54 the responder received a call but gave no
nonempty reply in the window. In 14 a reply had already matched
a different event. The corresponding counts for
Qwen3-VL-4B-Instruct were 100, 11 and 20. A window can contain
several calls, and windows can overlap. Of 757 calls, 168 yielded
no usable reply from Qwen3-VL-8B and 31 from Qwen3-VL-4B.

The 100 windows missed by both models point to the monitor.
In 48, $p_{\rm on}$ never reached 0.25. Another 12 reached that
floor but produced no pulse. Three had pulses only during cooldown.
In the remaining 37 a pulse occurred outside cooldown, but the
watch had yet to rearm after the preceding call.

\SFfig{rec-misses}{fig:rec-misses}{``How many times does the event:
tennis swing happen?'' S1 missed the first and third windows.
Neither in-window call produced a usable 8B reply. The 4B reply
at 41\,s was \texttt{1}. It earned timing credit for the fourth
swing despite the incorrect count. Labels show seconds, not counts.}

Why did the same call times yield so many more empty 8B replies?
OneStreamer-4B encodes the response marker as one token, whereas
the Qwen3-VL models use three. We tested whether supplying this
marker forced the model to stop. We chose the 12 shortest prefixes
ending at the first count call without using the target times.
With greedy decoding, both models reproduced the supplied marker
and the same continuation when the marker was omitted.

Changing to a plain instruction that requested a count or an explicit
\texttt{WAIT} eliminated empty replies in the pilot. It also changed
the conversation history and answer format, so we tested the complete
policy on full streams before drawing conclusions about timing.

\clearpage
\setlength{\parskip}{5pt plus .5pt minus .4pt}
\subsection{Replaying the complete counting streams}\label{app:rec-replay}
\input{evidence/rec-replay}

A change to the first prompt can affect every later count. We
replay all 82 counting requests with each frozen Qwen3-VL responder,
keeping the 48 clue and 42 step requests unchanged.

To separate call timing from delivery, we first calibrate the
Omni AV monitor in \Tab{tab:main}C against event times. We search
48 combinations of onset floor, minimum rise and cooldown on the 87
internal calibration streams. The objective is call-time $F_1$,
allowing at most 10\% more calls. The selected values are 0.15,
0.10 and 3\,s, compared with 0.25, 0.05 and 2\,s originally.
We freeze them before evaluating the 89 held-out streams and
the benchmark. No responder output enters this selection.

\begin{SFtable}
\begin{tabular*}{\linewidth}{@{\extracolsep{\fill}\hspace{4pt}}lcccccccc@{\hspace{4pt}}}
\toprule
& & & \multicolumn{3}{c}{\Head{Original gate}} &
\multicolumn{3}{c@{}}{\Head{AV-calibrated gate}}\\
\cmidrule(lr){4-6}\cmidrule(l){7-9}
\SFRowFill{SFHeaderFill}
\Head{Split} & \Head{Requests} & \Head{Events}
& \Head{Calls} & \Head{Hits} & \Head{$F_1$}
& \Head{Calls} & \Head{Hits} & \Head{$F_1$}\\
\midrule
\SFRecGates
\bottomrule
\end{tabular*}
\captionof{table}{Timing of S1 calls alone. A hit matches a call to one
reference event within two seconds. These scores do not require an answer.
The calibrated gate made fewer calls on all three splits.}
\label{tab:rec-gates}
\end{SFtable}

We then vary how the responder answers (\Tab{tab:rec-replay}).
The first three policies share call times and sampling seed but
keep separate reply histories. The fourth uses the plain instruction
at the recalibrated times. In both plain runs the model sees up to
64 timestamped frames and its own earlier reports. Only a positive
integer counts as a reply. We treat \texttt{WAIT} and zero as
abstentions.

\begin{SFtable}
\setlength{\tabcolsep}{3pt}
\renewcommand{\arraystretch}{1.11}
\begin{tabular*}{\linewidth}{@{\extracolsep{\fill}}lcccccc@{}}
\toprule
& \multicolumn{5}{c}{\Head{Counting}} & \Head{Overall}\\
\cmidrule(lr){2-6}\cmidrule(l){7-7}
\Head{Policy} & \Head{Replies} & \Head{Hits} & \Head{Precision}
& \Head{Recall} & \Head{$F_1$} & \Head{$F_1$}\\
\midrule
\SFBlockRow{SFRowMain}{7}{(a)}{Qwen3-VL-4B-Instruct}
Forced prefix & 726 & 198 & 35.74 & 58.02 & 44.24 & 32.44\\
No prefix & 727 & 197 & 35.05 & 56.92 & 43.38 & 32.16\\
Plain instruction & 313 & 119 & 38.24 & 37.48 & 37.86 & 30.32\\
Plain + AV calibration & 227 & 105 & 51.22 & 37.21 & 43.10 & 32.07\\
\ThinRule
\SFBlockRow{SFRowOther}{7}{(b)}{Qwen3-VL-8B-Instruct}
Forced prefix & 589 & 161 & 29.63 & 46.93 & 36.32 & 29.99\\
No prefix & 543 & 147 & 28.83 & 40.84 & 33.80 & 29.15\\
Plain instruction & 457 & 156 & 38.27 & 47.29 & 42.30 & 31.98\\
Plain + AV calibration & 316 & 139 & 55.62 & 47.33 & 51.14 & 34.93\\
\bottomrule
\end{tabular*}
\captionof{table}{Hits count matched events. Precision and recall average
over counting requests. Overall $F_1$ also includes clue and step requests.}
\label{tab:rec-replay}
\end{SFtable}

With the prefix, both models reproduced all archived replies.
All 168 empty Qwen3-VL-8B continuations began with the end token. Without
the prefix, the model generated the tag and stopped immediately
207 times. The plain instruction raised count $F_1$ from 36.32
to 42.30. AV calibration raised it further to 51.14. The gain came
from precision, which nearly doubled. The model emitted 177 unmatched
replies instead of 428 and matched fewer events (139 versus 161).
Mean recall changed by less than half a point.

For Qwen3-VL-4B the precision gain came at a larger cost in recall. With the
plain instruction at the original times, it abstained 444 times
versus 300 for Qwen3-VL-8B. After calibration, precision reached
51.22\%, but recall fell from 58.02\% to 37.21\%. Its overall score
fell from 32.44 to 32.07. We retain the original protocol for both
responders in \Tab{tab:main}C.

With the plain instruction and the calibrated gate, Qwen3-VL-8B
answered \texttt{1}, \texttt{2} and \texttt{3} at 4, 22 and 42\,s
in \Fig{fig:rec-misses}. The first two replies matched. No reply
matched the third swing, and the final reply was one second past
the end of the last window.

%% file: evidence/rec-replay.tex
\newcommand{\SFRecGates}{%
Calibration & 87 & 302 & 308 & 172 & 58.93 & 259 & 161 & 62.22\\
Holdout & 89 & 309 & 330 & 166 & 52.02 & 308 & 176 & 62.33\\
OVO counts & 82 & 329 & 757 & 206 & 45.36 & 516 & 186 & 53.29\\
}
\newcommand{\SFRecSmall}{%
Forced prefix & 757 & 726 & 31 & 0 & 0 & 198 & 35.74 & 58.02 & 44.24 & 32.44\\
No prefix & 757 & 727 & 27 & 3 & 0 & 197 & 35.05 & 56.92 & 43.38 & 32.16\\
Plain instruction & 757 & 313 & 0 & 444 & 0 & 119 & 38.24 & 37.48 & 37.86 & 30.32\\
Plain + AV calibration & 516 & 227 & 0 & 289 & 0 & 105 & 51.22 & 37.21 & 43.10 & 32.07\\
}
\newcommand{\SFRecLarge}{%
Forced prefix & 757 & 589 & 168 & 0 & 0 & 161 & 29.63 & 46.93 & 36.32 & 29.99\\
No prefix & 757 & 543 & 207 & 7 & 0 & 147 & 28.83 & 40.84 & 33.80 & 29.15\\
Plain instruction & 757 & 457 & 0 & 300 & 0 & 156 & 38.27 & 47.29 & 42.30 & 31.98\\
Plain + AV calibration & 516 & 316 & 0 & 200 & 0 & 139 & 55.62 & 47.33 & 51.14 & 34.93\\
}

%% file: sections/decision-chains.tex
\clearpage
\SFsection{From a user rule to a reply}\label{app:chains}
\setlength{\parskip}{6pt plus .5pt minus .4pt}
\subsection{Five first replies}\label{app:examples}
A missed event can result from an early proposal, a failed check
or the responder's decision to wait. We follow five independent
requests through the visual Qwen3-VL-4B monitor and OneStreamer-4B
in \Tab{tab:main}B. Each example pairs the frames available at
the first reply with the decision that led to it.

  \par\addvspace{5pt}\noindent
  \begin{minipage}{\linewidth}\centering\setlength{\parskip}{0pt}%
    \begingroup\fontfamily{qpl}\selectfont
\input{figures/replay-style.tex}    \resizebox{\linewidth}{!}{\ignorespaces\input{figures/replay-recorded.tex}\unskip}%
    \endgroup\par
    
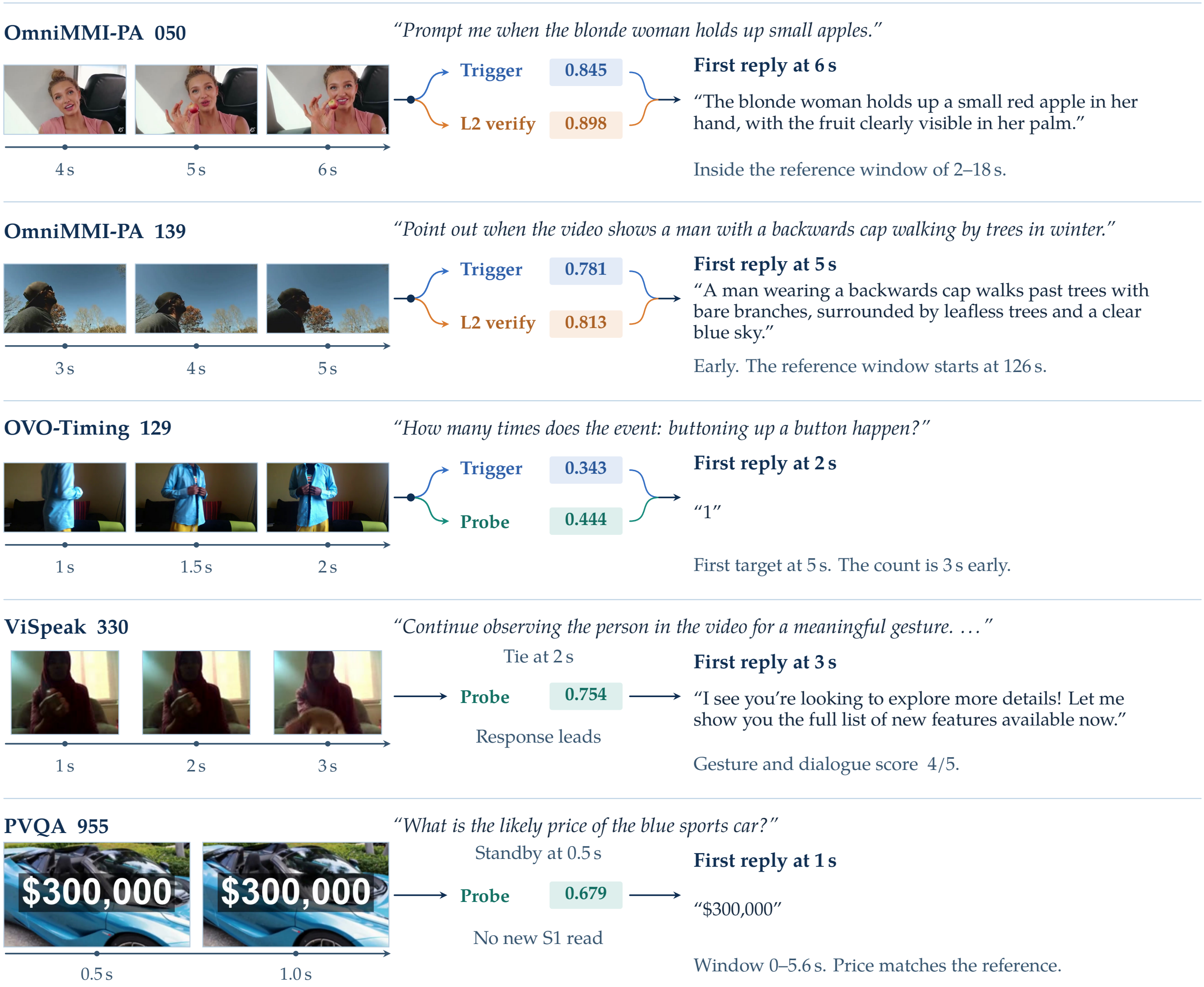
\captionof{figure}{Selected inputs and first replies.
Trigger and L2 give the onset and verification probabilities. Probe gives the
responder's probability of speaking. Times mark the ends of observation intervals.}\label{fig:request-traces}%
  \end{minipage}\par\addvspace{5pt}

Both OmniMMI-PA requests in \Fig{fig:request-traces} pass verification.
The apple appears within the target interval, but the man in a cap is
visible long before the annotated walk. Seeing the same detail in
adjacent frames can confirm that an object is present while leaving
the start of the action unresolved.

In OVO-Timing~129, a count at 2\,s precedes the first target by
three seconds. The request stays active, so a later reply can still
match that event. The responder reports eight counts for four
annotated events. All four receive a match, giving full recall but
only 50\% precision.

The last two cases show how the responder can change the timing.
In ViSpeak~330 it waits despite strong evidence from the monitor.
In PVQA~955 it gives the correct price before the monitor runs
again. We examine what changed between the final two observations
in each example below.

\clearpage
\subsection{What changed just before the reply?}\label{app:traces}
\setlength{\parskip}{6pt plus .5pt minus .4pt}
In both OmniMMI-PA examples, a proposal reaches the user only
after verification. The controller accepts a proposal if the L2
probability reaches 0.88 or if two proposals within two seconds
each reach 0.75 (\App{app:policy}). \Fig{fig:verification-traces}
shows how the two paths can lead to different outcomes.

  \par\addvspace{5pt}\noindent
  \begin{minipage}{\linewidth}\centering\setlength{\parskip}{0pt}%
    \begingroup\fontfamily{qpl}\selectfont
\input{figures/replay-style.tex}    \resizebox{\linewidth}{!}{\ignorespaces\input{figures/replay-verify.tex}\unskip}%
    \endgroup\par
    
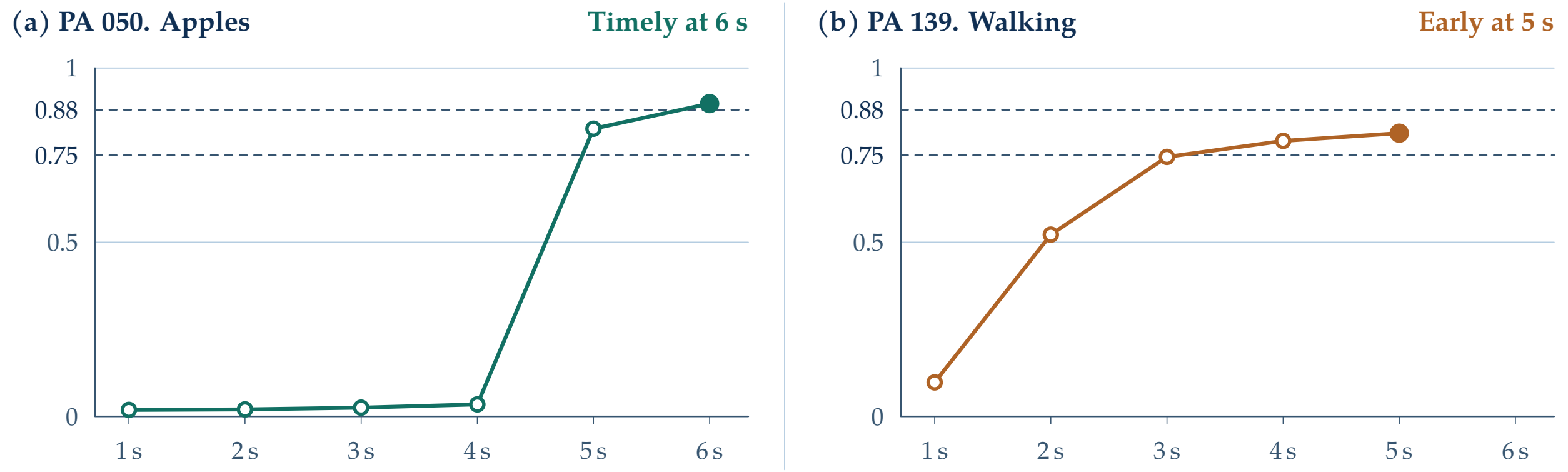
\captionof{figure}{Verification probability
at each observation. Dashed lines mark the two thresholds. A filled
circle marks the first reply. Both traces stop when the request ends.}\label{fig:verification-traces}%
  \end{minipage}\par\addvspace{5pt}

In PA~050, the first proposal at 5\,s scores 0.826. The controller
waits. At 6\,s the score rises to 0.898, satisfying both conditions
within the 2--18\,s response window. In PA~139, the score narrowly
misses 0.75 at 3\,s. It reaches 0.791 and 0.813 at 4 and 5\,s.
Together these proposals trigger a reply 121\,s early. The cap and
bare trees persist across frames, but confirming those details
twice does not establish when the walk begins.

For the other three requests the controller also probes the
responder before generating text. \Tab{tab:decision-traces} shows
the last two probes for each request. The responder can wait
despite strong evidence from the monitor, or speak before the
next monitor update.

\begin{SFtable}
\renewcommand{\arraystretch}{1.12}
\begin{tabular*}{\linewidth}{@{\extracolsep{\fill}\hspace{4pt}}lcccccc@{\hspace{4pt}}}
\toprule
 & & \Head{Monitor} & \multicolumn{3}{c}{\Head{Responder probe}} & \\
\cmidrule(lr){3-3}\cmidrule(lr){4-6}
\SFRowFill{SFHeaderFill}
\Head{Request} & \Head{Time (s)} & \Head{$p_{\rm on}$} &
\Head{Silence} & \Head{Standby} & \Head{Reply} & \Head{Action}\\
\midrule
\multirow{2}{*}{OVO-Timing 129} & 1 & 0.095 & 0.989 & 0.002 & 0.009 & Silence\\
 & 2 & 0.343 & 0.503 & 0.053 & 0.444 & Reply\\
\ThinRule
\multirow{2}{*}{ViSpeak 330} & 2 & 0.975 & 0.002 & 0.499 & 0.499 & Standby\\
 & 3 & 0.985 & 0.001 & 0.245 & 0.754 & Reply\\
\ThinRule
\multirow{2}{*}{PVQA 955} & 0.5 & 0.476 & 0.032 & 0.731 & 0.237 & Standby\\
 & 1 & --- & 0.001 & 0.321 & 0.679 & Reply\\
\bottomrule
\end{tabular*}
\captionof{table}{Onset and probe probabilities before the first reply.
The dash indicates that the monitor did not run at that update.}
\label{tab:decision-traces}
\end{SFtable}

In OVO-Timing, the rise from 0.095 to 0.343 clears the onset
floor of 0.25 and the required increase of 0.05. This pulse lowers
the reply threshold from the combined silence and standby probability
of 0.556 to $0.556/1.5=0.371$. A reply probability of 0.444 now
suffices even though silence has the highest probability.

In ViSpeak, standby ties reply at 2\,s. The controller waits until
the reply probability reaches 0.754 at 3\,s. The judge awards 4/5.
On PVQA the responder sees a second frame while the monitor is
idle. It answers \$300,000 at 1\,s, earning 3/3. Repeating the
price at 3.5 and 5.5\,s adds no credit.

The accompanying source includes the complete traces, prompts and
ordered frames for seven probes and five generations. Reconstructed
inputs match the recorded message hashes and token counts. The
original output token IDs were not saved.

%% file: figures/replay-recorded.tex
\openGraph{672}{544}
\newcommand{\sample}[3]{%
\node[anchor=north west] at (#1,34) {\includegraphics[width=67bp,height=38bp]{assets/print/\demo-#2.jpg}};
\draw[hair] (#1,34)rectangle++(67,38);
\fill[grey] ({#1+33.5},79) circle(1.5bp);
\node[font=\foot,text=grey] at ({#1+33.5},91){#3\,s};}
\newcommand{\example}[6]{%
\def\demo{#1}\draw[hair](8,0)--(664,0);
\node[anchor=west,font=\lbl,text=navy] at (8,16){#2};
\node[anchor=west,font=\regular\itshape] at (221,16){\tc{#3}};
\draw[edge=grey] (9,79)--(220,79);
#4
\draw[navy,line width=.9bp] (222,53)--(231,53);
\draw[edge=blue] (231,53)..controls(244,53)and(237,38)..(252,38);
\draw[edge=amber] (231,53)..controls(244,53)and(237,67)..(252,67);
\fill[navy] (231,53)circle(2.2bp);
\node[anchor=west,font=\smalltx\bfseries,text=deepblue] at (258,38){Trigger};
\node[anchor=west,font=\smalltx\bfseries,text=deepamber] at (258,67){L2 verify};
\tagat{327}{38}{40}{15}{blue}{#5}
\tagat{327}{67}{40}{15}{amber}{#6}
\draw[blue,line width=.8bp] (351,38)..controls(363,38)and(355,53)..(367,53);
\draw[amber,line width=.8bp] (351,67)..controls(363,67)and(355,53)..(367,53);
\draw[edge=navy] (367,53)--(379,53);
}
\newcommand{\replyrow}[3]{%
\node[anchor=west,font=\regular\bfseries,text=navy] at (386,35){First reply at #1\,s};
\node[anchor=west,font=\smalltx,align=left,text=ink] at (386,61){#2};
\node[anchor=west,font=\smalltx,text=grey] at (386,91){#3};}
\begin{scope}[shift={(0,0)}]
\example{pa-050}{OmniMMI-PA\ \ 050}{Prompt me when the blonde woman holds up small apples.}
{\sample{8}{3}{4}\sample{80}{4}{5}\sample{152}{5}{6}}{0.845}{0.898}
\replyrow{6}{\textquotedblleft{}The blonde woman holds up a small red apple in her\\ hand, with the fruit clearly visible in her palm.\textquotedblright{}}{Inside the reference window of 2--18\,s.}
\end{scope}
\begin{scope}[shift={(0,109)}]
\example{pa-139}{OmniMMI-PA\ \ 139}{Point out when the video shows a man with a backwards cap walking by trees in winter.}
{\sample{8}{2}{3}\sample{80}{3}{4}\sample{152}{4}{5}}{0.781}{0.813}
\replyrow{5}{\textquotedblleft{}A man wearing a backwards cap walks past trees with\\bare branches, surrounded by leafless trees and a clear\\blue sky.\textquotedblright{}}{Early. The reference window starts at 126\,s.}
\end{scope}
\begin{scope}[shift={(0,218)}]
\draw[hair](8,0)--(664,0);
\node[anchor=west,font=\lbl,text=navy] at (8,16){OVO-Timing\ \ 129};
\node[anchor=west,font=\regular\itshape] at (221,16){\tc{How many times does the event: buttoning up a button happen?}};
\def\demo{ovo-129}
\draw[edge=grey] (9,79)--(220,79);
\sample{8}{3}{1}\sample{80}{5}{1.5}\sample{152}{7}{2}
\draw[navy,line width=.9bp] (222,53)--(231,53);\draw[edge=blue](231,53)..controls(246,53)and(237,38)..(252,38);\draw[edge=green] (231,53)..controls(246,53)and(237,66)..(252,66);\fill[navy](231,53)circle(2.2bp);
\node[anchor=west,font=\smalltx\bfseries,text=deepblue] at (258,38){Trigger};
\tagat{327}{38}{40}{15}{blue}{0.343}
\draw[blue,line width=.8bp] (351,38)..controls(363,38)and(355,53)..(367,53);
\draw[green,line width=.8bp] (351,66)..controls(363,66)and(355,53)..(367,53);
\draw[edge=navy] (367,53)--(379,53);
\node[anchor=west,font=\smalltx\bfseries,text=deepgreen] at (258,66){Probe};
\tagat{327}{66}{40}{15}{green}{0.444}
\replyrow{2}{\tc{1}}{First target at 5\,s. The count is 3\,s early.}
\end{scope}

\begin{scope}[shift={(0,327)}]
\draw[hair](8,0)--(664,0);
\node[anchor=west,font=\lbl,text=navy] at (8,16){ViSpeak\ \ 330};
\node[anchor=west,font=\regular\itshape] at (221,16){\tc{Continue observing the person in the video for a meaningful gesture. \ldots}};
\def\demo{vs-330}
\draw[edge=grey] (9,79)--(220,79);
\foreach \xx/\idx/\timev in {12/0/1,84/1/2,156/2/3}{
 \node[anchor=north west] at (\xx,28){\includegraphics[width=59bp]{assets/print/vs-330-\idx.jpg}};
 \draw[hair] (\xx,28) rectangle ++(59,45.89);
 \fill[grey] ({\xx+29.5},79) circle(1.5bp);
 \node[font=\foot,text=grey] at ({\xx+29.5},91){\timev\,s};}
\draw[edge=navy] (222,53)--(251,53);
\node[anchor=west,font=\smalltx\bfseries,text=deepgreen] at (258,53){Probe};
\tagat{327}{53}{40}{15}{green}{0.754}
\node[font=\smalltx,text=grey] at (301,31){Tie at 2\,s};
\node[font=\smalltx,text=grey] at (301,76){Response leads};
\draw[edge=navy] (351,53)--(379,53);
\replyrow{3}{\textquotedblleft{}I see you're looking to explore more details! Let me\\show you the full list of new features available now.\textquotedblright{}}{Gesture and dialogue score\enspace 4/5.}
\end{scope}
\begin{scope}[shift={(0,436)}]
\draw[hair](8,0)--(664,0);
\node[anchor=west,font=\lbl,text=navy] at (8,16){PVQA\ \ 955};
\node[anchor=west,font=\regular\itshape] at (221,16){\tc{What is the likely price of the blue sports car?}};
\draw[edge=grey] (9,85)--(220,85);
\foreach \xx/\idx/\timev in {8/0/0.5,117/1/1.0}{
 \node[anchor=north west] at (\xx,24){\includegraphics[width=102bp]{assets/print/pvqa-955-\idx.jpg}};
 \draw[hair] (\xx,24) rectangle ++(102,57.375);
 \fill[grey] ({\xx+51},85) circle(1.5bp);
 \node[font=\foot,text=grey] at ({\xx+51},96){\timev\,s};}
\draw[edge=navy] (222,53)--(251,53);
\node[anchor=west,font=\smalltx\bfseries,text=deepgreen] at (258,53){Probe};
\tagat{327}{53}{40}{15}{green}{0.679}
\node[font=\smalltx,text=grey] at (301,31){Standby at 0.5\,s};
\node[font=\smalltx,text=grey] at (301,76){No new S1 read};
\draw[edge=navy] (351,53)--(379,53);
\replyrow{1}{\tc{\$300,000}}{Window 0--5.6\,s. Price matches the reference.}
\end{scope}
\closeGraph

%% file: figures/replay-verify.tex
\openGraph{648}{195}
\newcommand{\drawScoreAxis}[3]{%
  \node[anchor=west,text=navy,font=\lbl] at (4,9){#1};
  \node[anchor=east,text=#3,font=\lbl] at (309,9){#2};
  \foreach \y/\txt in {27/1,99/0.5,171/0}{
    \draw[hair] (39,\y)--(309,\y);
    \node[anchor=east,font=\smalltx,text=grey] at (32,\y){\txt};}
  \foreach \v in {0.75,0.88}{
    \pgfmathsetmacro{\yy}{171-144*\v}
    \draw[grey,dashed,line width=.73bp] (39,\yy)--(309,\yy);
    \node[anchor=east,font=\smalltx,text=navy] at (32,\yy){\v};}
  \draw[grey,line width=.65bp] (39,27)--(39,171)--(309,171);
  \foreach \t in {1,...,6}{
    \pgfmathsetmacro{\xx}{53+48*(\t-1)}
    \draw[grey] (\xx,171)--(\xx,174);
    \node[font=\smalltx,text=grey] at (\xx,185){\t\,s};}
}
\draw[hair] (324,0)--(324,193);

\begin{scope}[shift={(0,0)}]
\drawScoreAxis{(a) PA 050. Apples}{Timely at 6 s}{deepgreen}
\draw[deepgreen,line width=1.6bp] (53.0,168.302)--(101.0,168.097)--(149.0,167.372)--(197.0,166.032)--(245.0,52.074)--(293.0,41.692);
\draw[draw=deepgreen,fill=white,line width=1.4bp] (53.0,168.302) circle(2.7bp);
\draw[draw=deepgreen,fill=white,line width=1.4bp] (101.0,168.097) circle(2.7bp);
\draw[draw=deepgreen,fill=white,line width=1.4bp] (149.0,167.372) circle(2.7bp);
\draw[draw=deepgreen,fill=white,line width=1.4bp] (197.0,166.032) circle(2.7bp);
\draw[draw=deepgreen,fill=white,line width=1.4bp] (245.0,52.074) circle(2.7bp);
\fill[deepgreen] (293.0,41.692) circle(4.0bp);
\end{scope}

\begin{scope}[shift={(333,0)}]
\drawScoreAxis{(b) PA 139. Walking}{Early at 5 s}{deepamber}
\draw[deepamber,line width=1.6bp] (53.0,156.922)--(101.0,95.859)--(149.0,63.724)--(197.0,57.105)--(245.0,53.918);
\draw[draw=deepamber,fill=white,line width=1.4bp] (53.0,156.922) circle(2.7bp);
\draw[draw=deepamber,fill=white,line width=1.4bp] (101.0,95.859) circle(2.7bp);
\draw[draw=deepamber,fill=white,line width=1.4bp] (149.0,63.724) circle(2.7bp);
\draw[draw=deepamber,fill=white,line width=1.4bp] (197.0,57.105) circle(2.7bp);
\fill[deepamber] (245.0,53.918) circle(4.0bp);
\end{scope}
\closeGraph